\documentclass[pdflatex,sn-nature]{sn-jnl}

\usepackage{graphicx}%
\usepackage{multirow}%
\usepackage{amsmath,amssymb,amsfonts}%
\usepackage{amsthm}%
\usepackage{mathrsfs}%
\usepackage[title]{appendix}%
\usepackage{xcolor}%
\usepackage{textcomp}%
\usepackage{manyfoot}%
\usepackage{booktabs}%
\usepackage{algorithm}%
\usepackage{algorithmicx}%
\usepackage{algpseudocode}%
\usepackage{listings}%

\theoremstyle{thmstyleone}%
\theoremstyle{thmstyletwo}%

\theoremstyle{thmstylethree}%

\usepackage{longtable}

\begin{document}

\title[DeepEHR: a lightweight EHR foundation model for decision support in ICUs]{DeepEHR: a lightweight EHR foundation model for decision support in ICUs}

\author[1]{\fnm{Xiao} \sur{Yang}}\email{yangxiao.cs@gmail.com}

\author*[2,3]{\fnm{Xuejiao} \sur{Zhao}}\email{xjzhao@ntu.edu.sg}

\author[1]{\fnm{Zhiqi} \sur{Shen}}\email{zqshen@ntu.edu.sg}

\affil[1]{\orgdiv{College of Computing and Data Science}, \orgname{Nanyang Technological University}, \orgaddress{\country{Singapore}}}

\affil[2]{\orgdiv{Joint NTU-UBC Research Centre of Excellence in Active Living for the Elderly (LILY)}, \orgname{Nanyang Technological University}, \orgaddress{\country{Singapore}}}

\affil[3]{\orgdiv{Alibaba-NTU Global e-Sustainability CorpLab (ANGEL)}, \orgname{Nanyang Technological University}, \orgaddress{\country{Singapore}}}









\abstract{Foundation models pretrained on large-scale electronic health records (EHRs) can leverage patients' medical histories to support a wide range of clinical decisions. However, existing EHR foundation models struggle to process long event sequences and capture rapidly evolving clinical states in intensive care, while their computational demands limit deployment in resource-constrained hospitals. Here we present DeepEHR, a lightweight foundation model for intensive care pretrained through self-supervised learning on HarmoICU. This harmonised dataset comprises 420,830 intensive care stays and more than 348 million clinical events from eight publicly available databases. DeepEHR employs a dual-branch hierarchical architecture to process long sequences of clinical events. The event-type branch models individual event-type trajectories and their interactions, while the time-window branch tracks rapid changes in clinical states across successive time windows. With only 5.45 million encoder parameters, DeepEHR achieves the best overall performance among nine models across 134 clinical tasks grouped into six clinical task settings: in-hospital mortality prediction, remaining ICU length-of-stay prediction, ICU readmission prediction, disease phenotyping, procedure prediction and medication prediction. By combining a compact architecture with broad task adaptability, DeepEHR offers a promising foundation for clinical decision support in intensive care.}




\maketitle

\section{Introduction}\label{sec1}

Foundation models pretrained on large-scale electronic health records (EHRs) can learn transferable patient representations that support a wide range of clinical tasks and inform clinical decision-making~\cite{moor2023foundation,guo2023ehr}. These models have been used to characterise patients' health trajectories over months or years~\cite{shmatko2025learning,gadd2026survivehr}. In intensive care units (ICUs), however, patients' clinical states can change substantially within hours, necessitating continuous physiological monitoring and timely therapeutic interventions~\cite{harris2026perspective,bhavani2026time}. Frequent measurements of vital signs, laboratory tests and therapeutic interventions can generate sequences of hundreds or even thousands of heterogeneous clinical events for a single patient within just a few days~\cite{jang2025pulse,hyland2020early}. 
General-purpose EHR foundation models struggle both to process such long sequences of clinical events efficiently~\cite{wornow2025context, jang2025pulse} and to capture the rapidly evolving clinical states of critically ill patients~\cite{burger2025foundation, yang2026clin}.

The efficiency with which EHR foundation models process long sequences and their ability to capture rapidly evolving clinical states are constrained in part by how they model longitudinal EHRs. A common approach is to encode heterogeneous clinical events as a single chronological sequence~\cite{DBLP:journals/jamia/RedekopWKPCHHESA25, DBLP:journals/npjdm/RencJSWLBS24}. With standard self-attention, computational costs grow quadratically with sequence length, making complete ICU records expensive to process and often necessitating sequence truncation~\cite{wornow2025context, jang2025pulse}. Moreover, interleaving heterogeneous events can separate successive events of the same type by numerous intervening events, while leaving relationships among contemporaneous events implicit~\cite{jang2025pulse, lee2026structure}. Models must therefore infer both individual event-type trajectories and dependencies across event types, which are critical for detecting rapid changes in the clinical states of critically ill patients~\cite{harutyunyan2019multitask, wang2026expert}. Recent foundation models for intensive care have adopted sparse attention to reduce the computational cost of processing long event sequences~\cite{jang2025pulse} or aggregated clinical types at each time step to model the evolution of patient states~\cite{burger2025foundation}. The former still relies on a single event sequence to implicitly learn these structural relationships~\cite{lee2026structure}, whereas the latter combines heterogeneous clinical types before modelling their individual trajectories, obscuring their distinct temporal patterns within the shared representation~\cite{huang2026tnam, liu2024itransformer}.

Within existing frameworks for modelling longitudinal EHRs, increasing the number of parameters in EHR foundation models can improve performance across diverse clinical tasks~\cite{rajamohan2026scaling, zhang2025exploring}. However, the growing computational demands of larger models may exceed the resources available in many hospitals, limiting their clinical deployment~\cite{fallahpour2024ehrmamba, narang2026learning}. Computational efficiency is particularly important in intensive care, where rapidly evolving patient conditions necessitate frequent, low-latency risk assessments~\cite{solo2026efficient}. Furthermore, limited access to pretrained model weights and incomplete documentation of data preprocessing hinder independent validation and reuse across healthcare institutions~\cite{pang2025fomoh, gadd2026survivehr}.

Together, these limitations point to three key requirements for an intensive care foundation model. First, it should capture rapidly evolving clinical states across long sequences of clinical events. Second, it should achieve high predictive performance with few parameters and low computational cost. Third, it should support adaptation to new clinical tasks without further pretraining and enable independent validation and reuse across healthcare institutions.

Here we present DeepEHR, a lightweight foundation model for intensive care pretrained through self-supervised learning on HarmoICU. We constructed HarmoICU using a reusable harmonisation framework that integrates more than 348 million clinical events from 420,830 intensive care stays across eight publicly available EHR databases~\cite{wornow2023ehrshot, pollard2018eicu, hyland2020early, lim2024inspire, johnson2016mimic, johnson2023mimic, moukheiber2024northwestern, rodemund2023salzburg}. DeepEHR employs a dual-branch hierarchical architecture that organises clinical events by event type and time window to jointly model individual event-type trajectories, interactions across event types and the evolution of short-term clinical states. The DeepEHR encoder contains only 5.45 million parameters. By training task-specific prediction heads on representations extracted from the frozen encoder, DeepEHR can be adapted to diverse clinical tasks without further pretraining. Across 134 clinical tasks grouped into six clinical task settings, DeepEHR achieved the strongest overall performance among nine EHR foundation models, with only 3.7--5.0\% as many encoder parameters as the eight baseline models. We provide the model implementation and data harmonisation pipeline to facilitate independent evaluation and reuse. These findings highlight the potential of DeepEHR to support diverse clinical decisions in intensive care with a compact model architecture.

\section{Results}
\subsection{Evaluation setup}

HarmoICU comprises 420,830 ICU stays and more than 348 million clinical events across eight publicly available EHR databases (Extended Data Table~1). HarmoICU defines 226 harmonised clinical event types (Supplementary Table~1). We partitioned HarmoICU into 336,706 training and 84,124 test ICU stays and evaluated 134 clinical tasks across six clinical task settings. In-hospital mortality, remaining ICU length of stay (LOS) and time to ICU readmission each constituted a single task. Disease phenotyping, procedure prediction and medication prediction comprised 42 disease phenotypes, 3 procedure types and 86 medication classes, respectively (Supplementary Table~2). All models used clinical events recorded within the first 48 hours of each ICU stay and shared the same predefined training and test partitions, with task-specific eligibility criteria applied to each partition. Extended Data Table~2 summarises the numbers of eligible ICU stays and observed labels for each task setting. Extended Data Table~3 shows how many eligible stays each database contributed to each setting.

We compared DeepEHR with eight baselines grouped according to how they encode structured clinical events. Text-based EHR foundation models included ClinicalLongformer~\cite{li2023comparative}, MedBERT~\cite{vasantharajan2022medbert}, MEME~\cite{lee2025clinical} and BioClinical ModernBERT~\cite{sounack2025bioclinical}. Structured EHR foundation models included CLMBR~\cite{guo2024multi}, MOTOR~\cite{steinberg2024motor}, Context Clues--GPT~\cite{wornow2025context} and Context Clues--Mamba~\cite{wornow2025context}. Following self-supervised pretraining on HarmoICU, we froze the DeepEHR encoder and trained only task-specific prediction heads on the extracted ICU stay representations. We applied the same adaptation strategy to all eight baselines.

We summarised predictive performance across six clinical task settings. We assessed in-hospital mortality using the area under the receiver operating characteristic curve (AUROC), remaining ICU LOS using linearly weighted Cohen's $\kappa$ and time to ICU readmission using macro-averaged one-versus-rest AUROC. For disease phenotyping, procedure prediction and medication prediction, we calculated the AUROC for each binary target and averaged these values within each setting (macro-AUROC). We repeated downstream training with five different random seeds and report the mean and standard deviation of test performance across runs. We report AUROC values as percentages.

\begin{figure}[htbp]
    \centering
    \includegraphics[width=\textwidth]{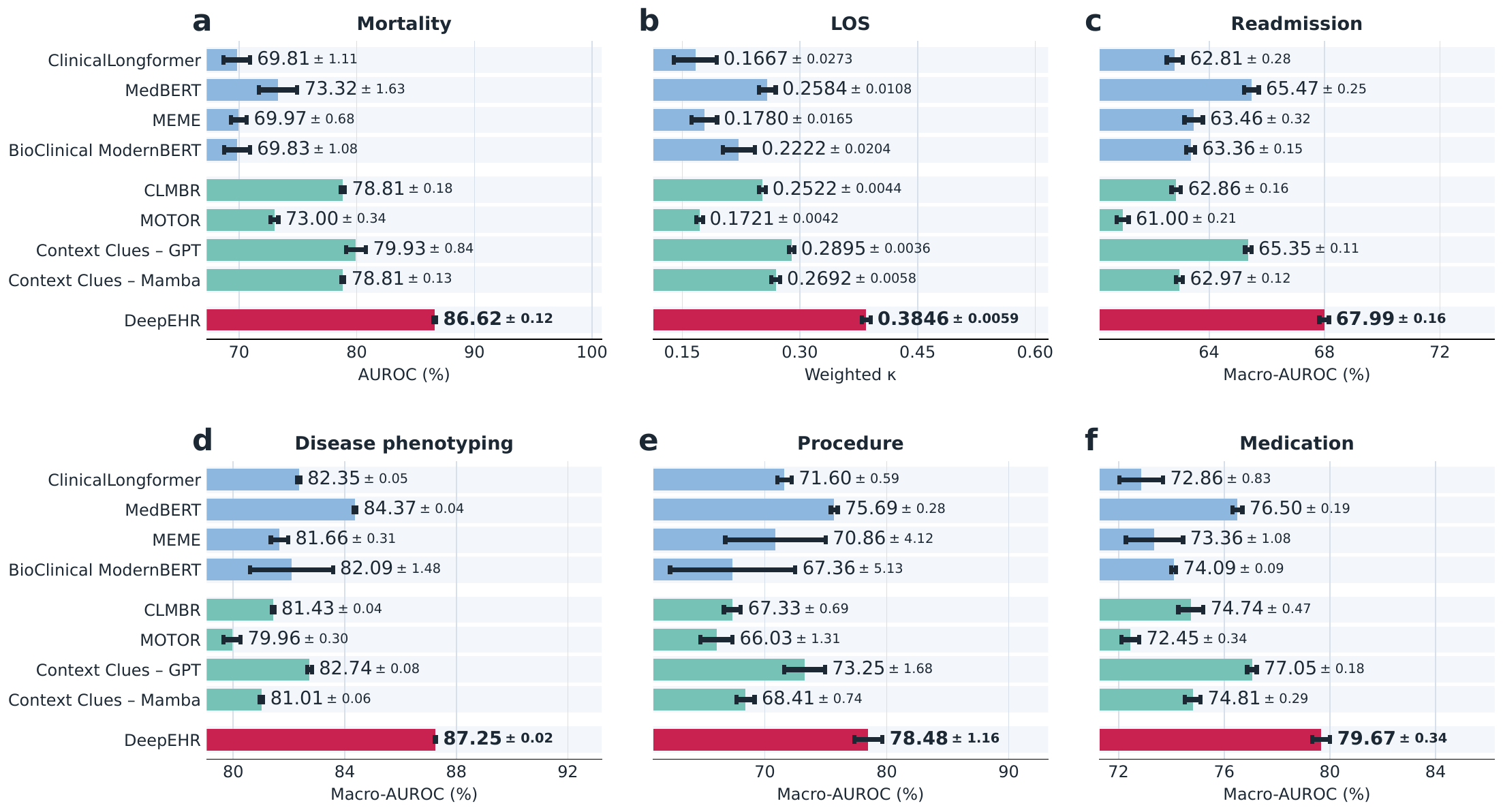}
    \caption{
    Overall predictive performance of DeepEHR and eight EHR foundation models.
    a--c, Performance on in-hospital mortality prediction,
    remaining ICU length-of-stay (LOS) prediction and ICU
    readmission prediction, respectively.
    d--f, Performance on disease phenotyping, procedure prediction
    and medication prediction, respectively.
    The highest mean performance in each panel is highlighted in bold.
    }
    \label{fig:overall_performance}
\end{figure}

\subsection{Overall performance}

To compare overall performance, we summarised the
134 clinical tasks into six clinical task settings.
In-hospital mortality, remaining ICU length of stay and time to
ICU readmission were evaluated individually, whereas performance
across 42 disease phenotypes, 3 procedure types and 86 medication
classes was aggregated within each setting using macro-AUROC.
DeepEHR outperformed all eight EHR foundation models across
all six clinical task settings (Fig.~\ref{fig:overall_performance}).
Compared with the strongest baseline in each setting, DeepEHR
improved the AUROC for mortality prediction by 6.69 percentage
points, the weighted $\kappa$ for length-of-stay prediction by
0.0951 and the macro-AUROC for readmission prediction by 2.52
percentage points.
The corresponding improvements in macro-AUROC for disease
phenotyping, procedure prediction and medication prediction
were 2.88, 2.79 and 2.62 percentage points, respectively.
At the individual task level, DeepEHR achieved the highest mean AUROC
for 39 of 42 disease phenotypes (92.9\%, Supplementary Table~3).
It also ranked first for 2 of 3 procedure types and 68 of 86 medication classes (79.1\%, Supplementary Table~4), indicating that its overall predictive advantage
extended across a broad range of clinical tasks.
We also visualised the pretrained ICU stay representations across all six clinical task settings
using a shared two-dimensional UMAP projection (Extended Data Fig.~1).

\begin{figure}[htbp]
    \centering
    \includegraphics[width=\textwidth]
    {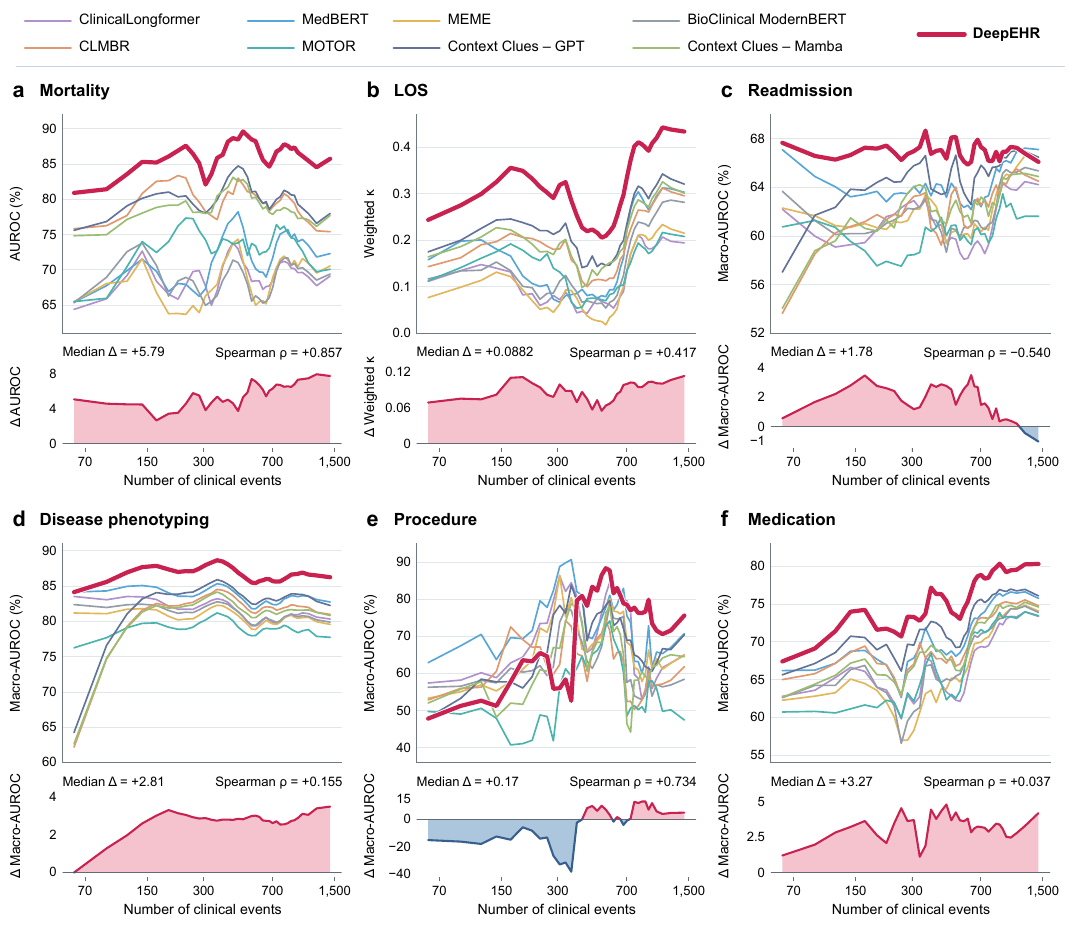}
    \caption{
    Performance on long clinical event sequences.
    a--c, In-hospital mortality prediction, remaining ICU
    length of stay (LOS) prediction and time to ICU
    readmission prediction, respectively.
    d--f, Disease phenotyping, procedure prediction and
    medication prediction, respectively.
    ICU stays were ranked in ascending order of clinical
    event count.
    Each sliding window covered 10\% of the ranked ICU
    stays and advanced by 2.5 percentage points, yielding
    37 overlapping windows.
    Lower plots show the performance difference
    ($\Delta$) between DeepEHR and the strongest baseline
    in each window.
    }
    \label{fig:performance_by_event_count}
\end{figure}

\subsection{Performance on long clinical event sequences}

To assess the performance of DeepEHR on long clinical event
sequences, we ranked ICU stays in ascending order of clinical
event count, which ranged from 1 to 34,787 events per stay.
We applied a sliding window covering 10\% of the ranked stays,
advancing by 2.5 percentage points at each step, yielding
37 overlapping windows
(Fig.~\ref{fig:performance_by_event_count}).
DeepEHR ranked first in all 37 windows for mortality,
remaining ICU length of stay and medication prediction.
It also ranked first in 36 windows for disease phenotyping,
35 for ICU readmission and 19 for procedure prediction.
The median performance difference between DeepEHR and the
strongest baseline within each window was positive across
all six task settings.

We used Spearman's rank correlation coefficient
($\rho$)~\cite{spearman1961proof} to assess how the predictive
advantage of DeepEHR varied with sequence length.
Values of $\rho$ closer to $+1$ indicate a stronger tendency
for the advantage of DeepEHR to increase with sequence length,
whereas values closer to $-1$ indicate the opposite trend.
The strongest positive correlations were observed for mortality
($\rho = 0.857$) and procedure prediction ($\rho = 0.734$),
followed by length-of-stay prediction ($\rho = 0.417$).
Although the correlations were weak for disease phenotyping
($\rho = 0.155$) and medication prediction ($\rho = 0.037$),
DeepEHR retained an advantage of 3.51 and 4.23 percentage
points, respectively, in the window with the highest event
counts.
ICU readmission was the only setting with a negative correlation
($\rho = -0.540$).
Overall, DeepEHR maintained its predictive advantage across
a broad range of sequence lengths and achieved the highest
performance in five of the six task settings among the 10\%
of ICU stays with the longest clinical event sequences.

\begin{figure}[htbp]
    \centering
\includegraphics[width=\textwidth]    {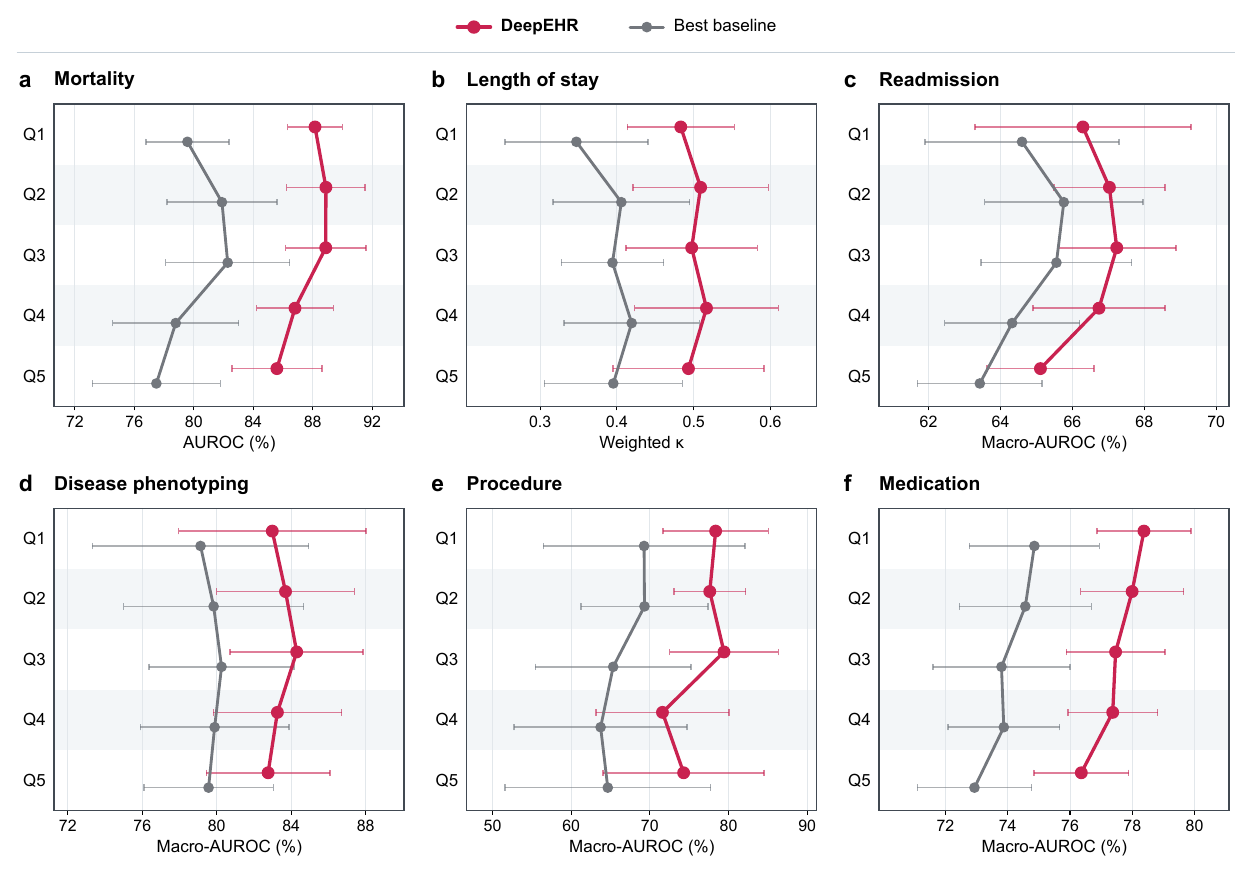}
    \caption{
    Predictive performance across different rates of
    physiological change.
    a--f, In-hospital mortality prediction, remaining ICU
    length-of-stay prediction, ICU readmission prediction,
    disease phenotyping, procedure prediction and medication
    prediction, respectively.
    ICU stays were independently stratified into five quintiles
    for each continuous clinical observation type, ranging
    from the lowest (Q1) to the highest (Q5) rate of
    physiological change.
    Pink and grey lines represent DeepEHR and the
    best-performing baseline in each quintile, respectively.
    Points and error bars indicate the mean and one standard
    deviation across eligible observation types.
    }
    \label{fig:performance_by_event_variability}
\end{figure}

\subsection{Performance under rapid physiological changes}

To assess whether DeepEHR maintains its predictive advantage
when patients' clinical states change rapidly, we characterised
the rate of physiological change using the root mean square
of successive differences (RMSSD) between consecutive hourly
median values of each continuous clinical observation type.
For each observation type, we ranked ICU stays by RMSSD and
divided them into five quintiles (Q1--Q5). We retained
observation types for which the median RMSSD increased
progressively from Q1 to Q5, ensuring that the five quintiles
represented distinct levels of physiological change.
Within each task setting, we further required that predictive
performance could be evaluated across all five quintiles,
each containing at least 50 eligible ICU stays.
In total, 27 distinct observation types were retained. DeepEHR achieved the highest mean
predictive performance in all 30 comparisons across the six
task settings and five quintiles
(Fig.~\ref{fig:performance_by_event_variability} and
Supplementary Table~5).

DeepEHR retained its predictive advantage across all six task
settings in the highest quintile of physiological change
(Q5). Compared with the best-performing baseline in each task
setting, DeepEHR improved AUROC by 8.11 percentage points
for mortality prediction and weighted $\kappa$ by 0.098 for
length-of-stay prediction. The corresponding improvements
in macro-AUROC were 1.69, 3.20, 9.64 and 3.43 percentage
points for ICU readmission prediction, disease phenotyping,
procedure prediction and medication prediction, respectively.
These results demonstrate that DeepEHR maintains its
predictive advantage across diverse clinical tasks even
when patients exhibit rapid physiological changes.

\begin{figure}[htbp]
    \centering
    \includegraphics[width=\textwidth]{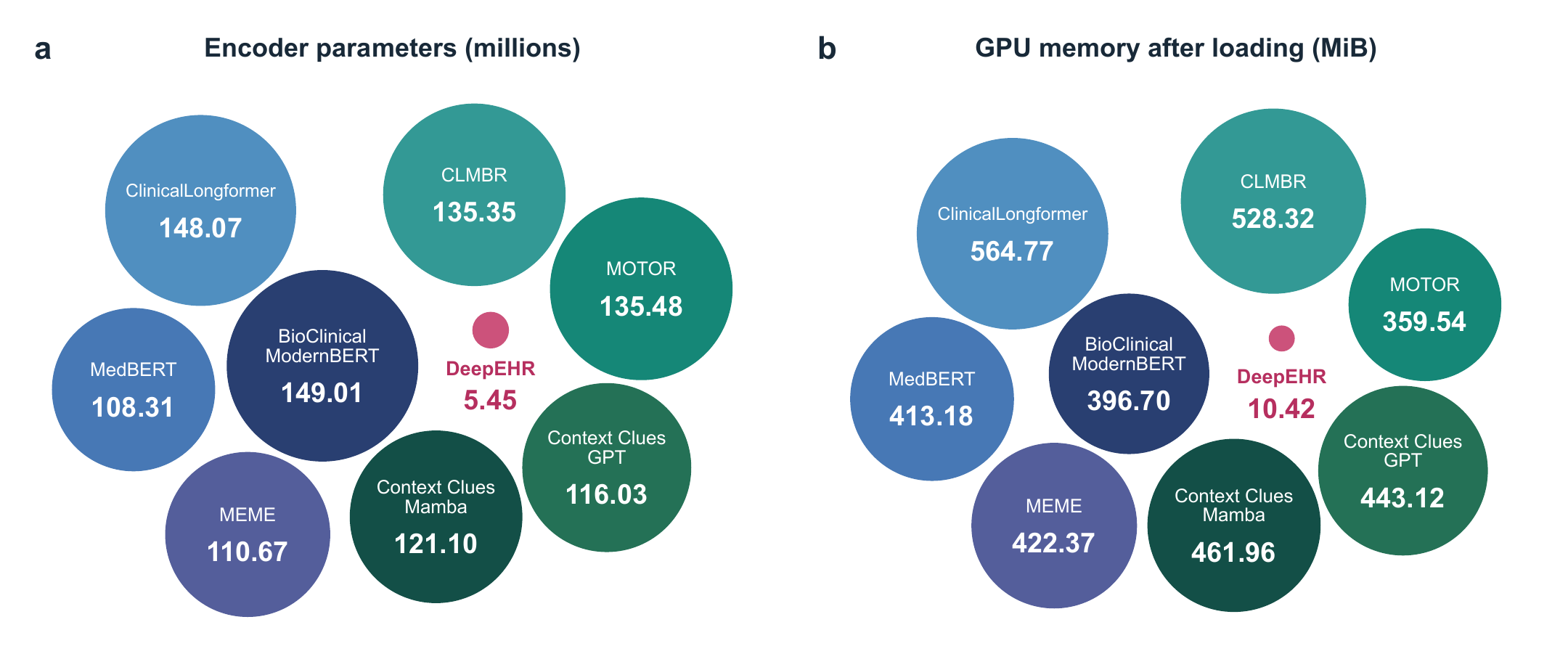}
    \caption{
    Deployment resource requirements of DeepEHR and eight EHR
    foundation models.
    \textbf{a,} Number of encoder parameters (millions).
    \textbf{b,} GPU memory usage after model loading (MiB).
    Circle areas are proportional to the corresponding values
    within each panel.
    }
    \label{fig:deployment_resources}
\end{figure}

\subsection{Deployment resource requirements}

We compared the encoder parameter counts and GPU memory usage after model loading of DeepEHR and the eight EHR foundation models (Fig.~\ref{fig:deployment_resources}). DeepEHR had the fewest parameters, with 5.45 million compared with 108.31--149.01 million for the baseline models. Even relative to MedBERT, the smallest baseline, DeepEHR required 95.0\% fewer parameters. DeepEHR also occupied the least GPU memory after loading, requiring only 10.42~MiB compared with 359.54--564.77~MiB for the baselines, a reduction of 97.1--98.2\%. Together, these results show that DeepEHR achieved superior predictive performance across all six clinical task settings with substantially fewer parameters and lower GPU memory usage after loading.

\begin{figure}[htbp]
    \centering
    \includegraphics[width=\textwidth]{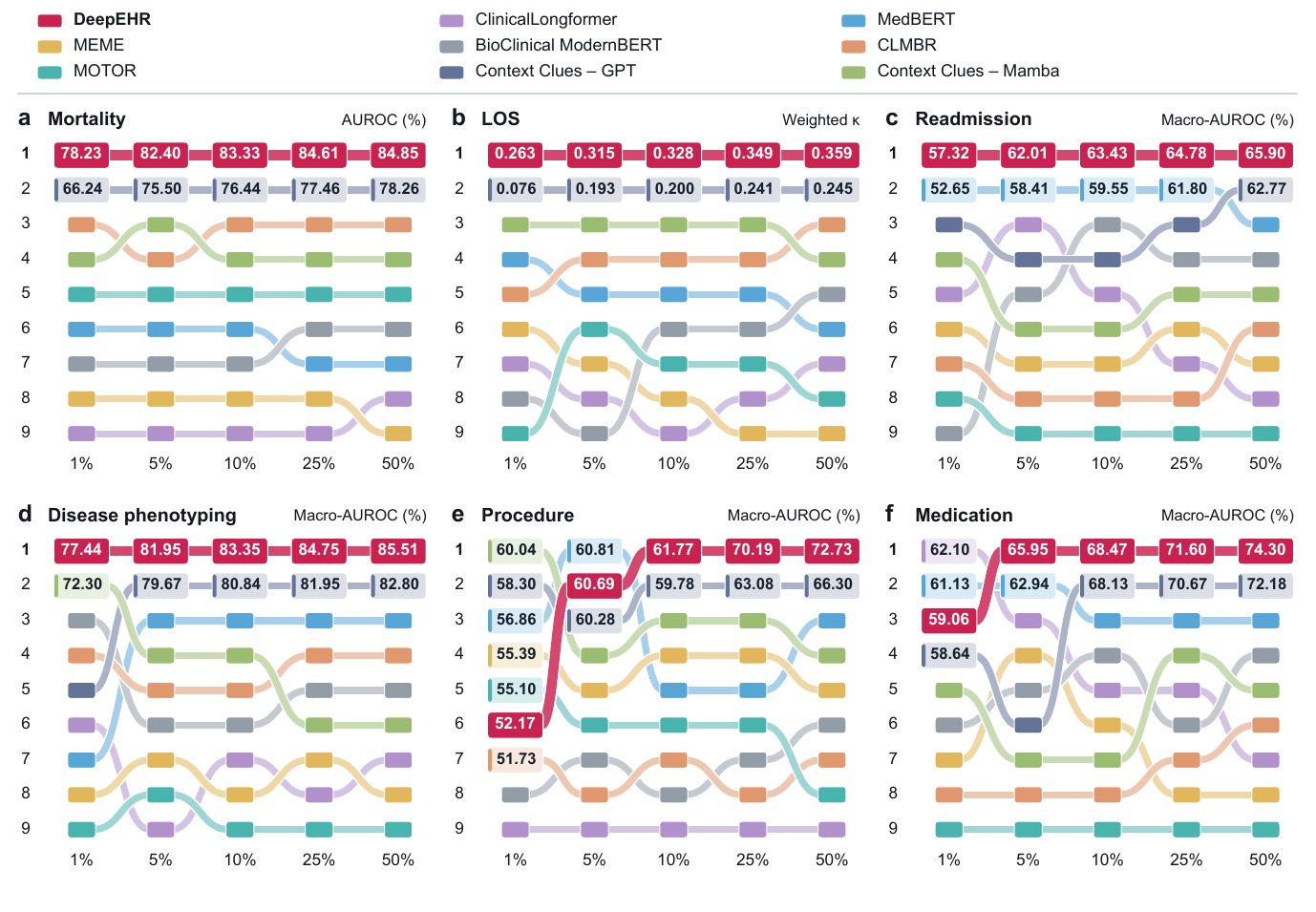}
    \caption{
    Performance of DeepEHR and eight EHR foundation models
    with limited labels.
    a--f, Predictive performance for in-hospital mortality, remaining ICU
    length of stay (LOS), ICU readmission, disease phenotyping, procedure
    prediction and medication prediction, respectively, using 1\%, 5\%,
    10\%, 25\% and 50\% of the labelled training data.
    Numerical values are shown for DeepEHR, all higher-ranked models
    and the model ranked immediately below DeepEHR.
    }
    \label{fig:label_efficiency}
\end{figure}

\subsection{Performance with limited labels}

We examined how predictive performance varied with the availability of labelled data by using 1\%, 5\%, 10\%, 25\% and 50\% of the labelled training data for downstream adaptation (Fig.~\ref{fig:label_efficiency}). DeepEHR ranked first in 27 of the 30 comparisons and consistently outperformed all eight baseline models across all five labelling fractions for mortality prediction, remaining ICU length-of-stay prediction, ICU readmission prediction and disease phenotyping. With only 10\% of the labelled data, DeepEHR outperformed every baseline model using 50\% of the labelled data in all four of these task settings. For example, DeepEHR achieved an AUROC of 83.33\% for in-hospital mortality prediction and a weighted $\kappa$ of 0.328 for remaining ICU length-of-stay prediction, compared with 78.26\% and 0.245, respectively, for the strongest baseline using five times as much labelled data.

For procedure and medication prediction, the advantage of DeepEHR emerged as more labelled data became available. With 1\% of the labelled data, DeepEHR ranked sixth for procedure prediction and third for medication prediction. It ranked first for medication prediction from 5\% onwards and for procedure prediction from 10\% onwards. At 50\%, DeepEHR achieved macro-AUROCs of 72.73\% and 74.30\% for procedure and medication prediction, respectively, compared with 66.30\% and 72.18\% for the strongest baselines. Together, these results demonstrate that DeepEHR can be adapted to diverse clinical tasks with limited labelled data.

\section{Discussion}
In this study, we developed DeepEHR, a lightweight EHR foundation model specifically designed for intensive care. To support its development and evaluation, we constructed HarmoICU by harmonising more than 348 million clinical events from 420,830 ICU stays across eight publicly available EHR databases. With only 5.45 million encoder parameters, DeepEHR outperformed eight EHR foundation models across all six clinical task settings encompassing 134 clinical tasks, while using substantially less GPU memory after loading. Through large-scale self-supervised pretraining, DeepEHR learns general-purpose clinical representations that support adaptation to diverse clinical tasks without further pretraining. We also provide the DeepEHR implementation and the reusable harmonisation framework developed for HarmoICU, including clinical event mappings and standardisation rules, to facilitate independent validation and reuse across healthcare institutions.

Our findings highlight the importance of preserving both individual event-type trajectories and relationships across event types when modelling longitudinal intensive care records. Previous studies have shown that modelling clinical types separately before integrating their representations improves predictive performance across multiple intensive care tasks~\cite{harutyunyan2019multitask}, and that explicitly incorporating temporal proximity and type relationships into attention mechanisms improves clinical prediction~\cite{lee2026structure}. Our results extend these observations to large-scale self-supervised pretraining of EHR foundation models. In each of the six clinical task settings, DeepEHR outperformed the strongest baseline in the majority of sliding windows across varying clinical event counts. Moreover, DeepEHR achieved the highest mean predictive performance across all six clinical task settings with the
most rapid physiological changes. Previous studies have also demonstrated the advantages of pretrained EHR foundation models over conventional supervised learning models when labelled data are limited~\cite{wornow2023ehrshot,guo2024multi}. Our comparison among nine EHR foundation models further showed that DeepEHR retained its predictive advantage across diverse clinical tasks with limited labelled data using the same frozen encoder. Together, these findings demonstrate the effectiveness of DeepEHR in modelling complex clinical event sequences and learning transferable clinical representations, highlighting its potential for clinical decision support in intensive care.

Increasing model size has been a common strategy for improving the predictive performance of EHR foundation models~\cite{zhang2025exploring,rajamohan2026scaling}. For example, scaling GatorTron from 345 million to 8.9 billion parameters improved performance across five clinical natural language processing tasks~\cite{yang2022large}. However, the hardware requirements of large models can constrain their deployment in healthcare institutions. At NYU Langone Health, NYUTron was deployed on a dedicated inference server equipped with two NVIDIA RTX 3090 GPUs and 128~GB of system memory~\cite{jiang2023health}. In a recent study of clinical information retrieval from Finnish EHRs, two of the 16 candidate language models were excluded because their memory requirements exceeded the available 160~GB of GPU memory~\cite{saukkoriipi2026automating}. DeepEHR achieved the highest predictive performance across all six clinical task settings with only 5.45 million encoder parameters, occupying less than 3\% of the GPU memory used by any of the eight baseline models after loading. These findings demonstrate that high predictive performance can be achieved with a compact EHR foundation model, highlighting the potential of DeepEHR for deployment in ICUs with limited computational resources.

In clinical practice, DeepEHR could support multiple aspects of clinical decision-making, including identifying patients at increased risk of mortality or early ICU readmission, estimating remaining ICU length of stay, recognising co-occurring diseases and anticipating potential procedures and medication prescriptions. Combining these predictions could enable clinicians to address more complex clinical questions. For example, clinicians could identify patients with suspected renal disease, an elevated mortality risk and a high likelihood of requiring specific clinical interventions for further assessment and prioritised monitoring. Beyond individual patient assessment, this ability to identify patients according to multiple clinical characteristics could facilitate candidate screening for clinical trials~\cite{jin2024matching}. The general-purpose clinical representations learned by DeepEHR could also support the investigation of disease heterogeneity and the identification of clinically meaningful patient subgroups~\cite{seymour2019derivation}. Furthermore, DeepEHR could serve as a specialised component of language model-based medical agents, complementing their clinical reasoning capabilities with longitudinal EHR representations and task-specific predictions.

There are also several limitations that need to be considered. First, although HarmoICU integrates eight publicly available EHR databases, limited access to large-scale clinical data continues to constrain the size and diversity of pretraining datasets. Future work could explore the use of synthetic EHRs~\cite{theodorou2023synthesize} to expand pretraining datasets and improve the representation of rare clinical events and underrepresented patient populations. Second, the generalisability of DeepEHR to healthcare institutions not represented in HarmoICU requires further validation. By making our model implementation and data harmonisation pipeline publicly available, we aim to facilitate independent evaluation across healthcare institutions and collect feedback from clinicians and researchers to guide further development. Third, DeepEHR primarily focuses on learning representations of the overall clinical state of individual patients, with limited interpretability regarding the contributions of specific clinical events and their temporal interactions to individual predictions. Future work will focus on identifying the clinical events and time intervals that contribute most to each prediction, enabling clinicians to better understand the basis of model predictions and broadening the applications of DeepEHR in clinical decision support.

\begin{figure}[htbp]
    \centering
    \includegraphics[width=\textwidth]
    {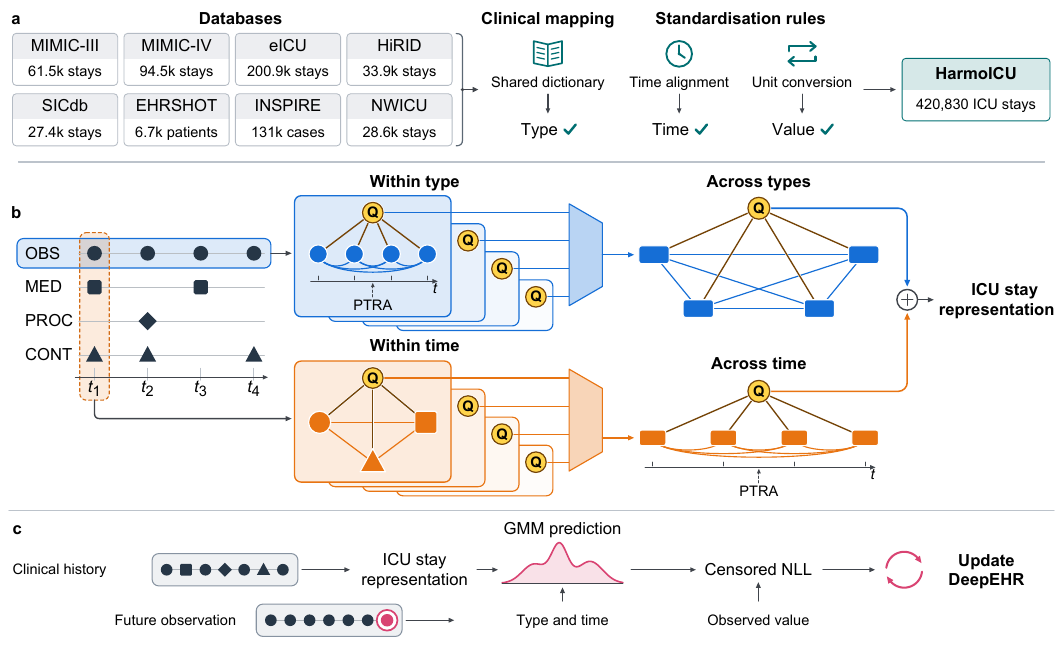}
    \caption{
    Overview of HarmoICU construction and DeepEHR.
    a, Construction of HarmoICU from eight publicly accessible
    EHR databases through clinical event mapping and
    standardisation of event times and values.
    b, Dual-branch hierarchical architecture of DeepEHR.
    The event-type branch (blue) models temporal dependencies
    within individual event types and interactions across
    event types. The time-window branch (orange) models
    relationships among events within each time window
    and the evolution of clinical states across time windows.
    The two branch representations are combined by
    element-wise addition to generate an ICU stay representation.
    c, Self-supervised pretraining through probabilistic
    forecasting of future clinical observations.
    Given the clinical history and the type and time of a
    future observation, DeepEHR predicts the probability
    distribution of its value using a Gaussian mixture
    model (GMM) and is optimised using a censored negative
    log-likelihood (NLL) loss.
    OBS, clinical observations; MED, medications;
    PROC, discrete procedures; CONT, continuous treatments;
    Q, learnable query token; PTRA, position--time rotary
    attention.
    }
    \label{fig:framework}
\end{figure}

\section{Methods}

\subsection{Construction of HarmoICU}
We constructed HarmoICU using longitudinal clinical records from eight publicly accessible EHR databases across four countries, including MIMIC-III~\cite{johnson2016mimic}, MIMIC-IV~\cite{johnson2023mimic}, eICU~\cite{pollard2018eicu}, EHRSHOT~\cite{wornow2023ehrshot} and NWICU~\cite{moukheiber2024northwestern} from the United States, HiRID~\cite{hyland2020early} from Switzerland, SICdb~\cite{rodemund2023salzburg} from Austria and INSPIRE~\cite{lim2024inspire} from South Korea. We treated each ICU stay as a unit and included stays with at least one eligible clinical event recorded within the first 48 hours after ICU admission. Extended Data Table~1 summarises the numbers of ICU stays, clinical event types and recorded events in each database.

To reconcile differences in clinical terminology, coding conventions, measurement units and recording practices across databases, we developed a reusable harmonisation framework comprising clinical event mappings and standardisation rules (Fig.~\ref{fig:framework}a). We constructed a shared mapping dictionary covering clinical observations, medications, discrete procedures and continuous treatments. For each event type, the dictionary linked a standardised clinical name to database-specific identifiers and names, including alternative terminology, abbreviations, spelling variants and misspellings. Clinically equivalent events recorded across different databases were thereby assigned to a common event type.

We standardised event times and values according to the clinical characteristics of individual event types. All event timestamps were aligned relative to ICU admission. For clinical observations, numerical values were converted to common measurement units, and records with invalid values or incompatible units were excluded. For medications, administration records without specified quantities were excluded. Discrete procedures were represented by their documented occurrence and continuous treatments by their duration in hours. Following harmonisation, each clinical event within an ICU stay was characterised by three attributes: event type, time and value. Additional EHR databases can be incorporated by extending the shared mapping dictionary and applying the corresponding standardisation rules.

Model inputs were restricted to clinical events recorded within the first 48 hours after ICU admission or until ICU discharge, whichever occurred first. Continuous treatments whose final durations were unavailable within the input window were excluded to prevent temporal information leakage. The 226 harmonised event types comprised 107 observation types, 97 medication types, 16 discrete procedure types and 6 continuous treatment types (Supplementary Table~1). The median number of clinical events recorded per ICU stay in the first 48 hours was 516 (Extended Data Fig.~2). Within each database, ICU stays were randomly partitioned into training and test sets at an approximate ratio of 8:2, with partition assignments retained across all downstream clinical tasks.

\subsection{Architecture of DeepEHR}

DeepEHR employs a dual-branch hierarchical architecture to model longitudinal clinical records from two complementary perspectives, event type and time window (Fig.~\ref{fig:framework}b). Given an ICU stay containing $N$ clinical events, its longitudinal record is represented as
\begin{equation}
    \mathcal{E} = \{(c_i,t_i,v_i)\}_{i=1}^{N},
\end{equation}
where $c_i$, $t_i$ and $v_i$ denote the event type, time relative to ICU admission and recorded value of the $i$-th clinical event, respectively. To incorporate the clinical semantics of different event types, we use BioLORD-2023~\cite{remy2024biolord} to generate fixed semantic embeddings from their standardised clinical names. The event-type embeddings and normalised event values are independently projected into a shared representation space and combined to form individual clinical event representations.

Both branches employ a hierarchical attention mechanism based on learnable query tokens\footnote{The number of learnable query tokens is configurable. DeepEHR uses four query tokens at each aggregation level.} to aggregate clinical information. At each level, the query tokens interact with the input representations through stacked self-attention layers~\cite{vaswani2017attention}, and their output representations are concatenated to form an aggregated representation. The event-type branch (Fig.~\ref{fig:framework}b, upper branch in blue) first groups clinical events by type and applies position--time rotary attention (PTRA) within each group to capture the longitudinal trajectories of individual event types, accounting for both chronological order and irregular time intervals. Standard self-attention is subsequently applied to the resulting representations to model dependencies across event types. In parallel, the time-window branch (Fig.~\ref{fig:framework}b, lower branch in orange) groups clinical events into non-overlapping time windows and applies standard self-attention within each window to capture interactions among contemporaneous clinical events, generating a representation of the local clinical state. PTRA is subsequently applied across time windows to model the longitudinal evolution of clinical states. The representations generated by the two branches are combined through element-wise addition to obtain the final ICU stay representation.

PTRA is developed by adapting the Dual-Calendar rotary position embedding (RoPE) mechanism~\cite{tcf2026} to longitudinal clinical records. To capture both the relative order of clinical events and the actual time intervals between them, PTRA combines rotary encoding of chronological positions with multi-period rotary encoding of time relative to ICU admission. Given the chronological position $p_i$ and elapsed time $t_i$ of a clinical event or time window, the rotary transformation is defined as
\begin{equation}
    \mathcal{R}(p_i,t_i)
    =
    \operatorname{BlockDiag}
    \left(
        R_{\mathrm{pos}}(p_i),
        R_{\mathrm{time}}(t_i)
    \right),
\end{equation}
where $R_{\mathrm{pos}}(p_i)$ and $R_{\mathrm{time}}(t_i)$ denote the rotary transformations for chronological position and elapsed time, respectively. Their rotation angles are defined as
\begin{equation}
    \theta^{\mathrm{pos}}_{i,k}
    = p_i \cdot 10000^{-2k/d_{\mathrm{pos}}},
    \quad k=0,\ldots,d_{\mathrm{pos}}/2-1,
\end{equation}
\begin{equation}
    \theta^{\mathrm{time}}_{i,k}
    = \frac{2\pi t_i}{T_k},
    \quad k=1,\ldots,d_{\mathrm{time}}/2,
\end{equation}
where $d_{\mathrm{pos}}$ and $d_{\mathrm{time}}$ denote the dimensions allocated to the two rotary components, respectively, and $T_k$ denotes the rotation period of the $k$-th temporal frequency. The use of multiple rotation periods enables PTRA to capture temporal dependencies at different timescales.

\subsection{Self-supervised pretraining}

We pretrained DeepEHR through continuous-time probabilistic forecasting to learn clinical representations without relying on task-specific labels (Fig.~\ref{fig:framework}c). For each ICU stay, we randomly selected a temporal cutoff within the observation window. The DeepEHR encoder processed all clinical events recorded before the cutoff to generate an ICU stay representation $\mathbf{z}$, while subsequent clinical observations were sampled as forecasting targets. The temporal cutoff and forecasting targets were resampled at each training epoch, with targets stratified by observation type and forecasting horizon. Each forecasting query specified the type $c_i$ and time $t_i$ of a future clinical observation, with its recorded value withheld from the model. This formulation enabled DeepEHR to learn the temporal evolution of clinical observations from heterogeneous and irregularly sampled clinical histories.

Given the ICU stay representation $\mathbf{z}$, observation type $c_i$ and observation time $t_i$ relative to ICU admission, a shared forecasting head predicted the conditional probability distribution of the future observation value using a Gaussian mixture model (GMM). For a given temporal cutoff, the predicted distribution is expressed as
\begin{equation}
    p(v_i^{*} \mid \mathbf{z},c_i,t_i)
    =
    \sum_{k=1}^{K}
    \pi_{i,k}
    \mathcal{N}(v_i^{*};\mu_{i,k},\sigma_{i,k}^{2}),
\end{equation}
where $v_i^{*}$ denotes the latent normalised observation value before clipping, $K$ is the number of Gaussian components, and $\pi_{i,k}$, $\mu_{i,k}$ and $\sigma_{i,k}$ denote the mixture weight, mean and standard deviation of the $k$-th component, respectively. The mixture distribution allows the model to capture variability and uncertainty in future clinical observations.

Normalised observation values were clipped to a predefined interval $[L,U]$ to limit the influence of extreme values. Consequently, observations at the clipping boundaries may represent values beyond these bounds. To account for this censoring, we employed a censored negative log-likelihood (NLL) loss. Given the clipped observation value $v_i$, the loss $\ell_i$ for the $i$-th forecasting target is defined as
\begin{equation}
    \ell_i =
    \begin{cases}
        -\log F_i(L), & v_i \leq L, \\[4pt]
        -\log f_i(v_i), & L < v_i < U, \\[4pt]
        -\log \left[1-F_i(U)\right], & v_i \geq U,
    \end{cases}
\end{equation}
where $f_i$ and $F_i$ denote the probability density function and cumulative distribution function of the predicted Gaussian mixture, respectively. To prevent frequently recorded observation types and ICU stays with more forecasting targets from dominating pretraining, we formulated a type- and stay-balanced objective,
\begin{equation}
    \mathcal{L}_{\mathrm{SSL}}
    =
    \frac{1}{B}
    \sum_{b=1}^{B}
    \frac{1}{|\mathcal{C}_b|}
    \sum_{c\in\mathcal{C}_b}
    \frac{1}{|\mathcal{Q}_{b,c}|}
    \sum_{i\in\mathcal{Q}_{b,c}}
    \ell_i,
\end{equation}
where $B$ denotes the number of ICU stays in a training batch, $\mathcal{C}_b$ denotes the set of sampled observation types for the $b$-th ICU stay, and $\mathcal{Q}_{b,c}$ denotes the set of forecasting target indices for observation type $c$ within that stay. The loss was first averaged across targets of the same observation type, then across observation types within each ICU stay and finally across ICU stays. The DeepEHR encoder and forecasting head were jointly optimised using this objective. Extended Data Fig.~3 shows the training and validation loss, the learning rate and the forecasting error over 100 pretraining epochs. Extended Data Fig.~4 illustrates forecasts for four clinical types, and Extended Data Fig.~5 shows an example predictive distribution and compares empirical with nominal prediction interval coverage.

\subsection{Clinical task definitions}

We defined 134 clinical tasks across six clinical task settings by applying task-specific eligibility criteria and label definitions to HarmoICU. Supplementary Table~2 provides the definition and label distribution for each of the 134 clinical tasks.

In-hospital mortality prediction was formulated as a binary classification task to predict death during the remainder of the hospitalisation among patients who were alive and remained in the ICU 48 hours after admission. Remaining ICU length-of-stay prediction was formulated as a six-class classification task among patients who stayed in the ICU for more than 48 hours and survived to ICU discharge. The remaining length of stay from the 48-hour landmark was categorised into six intervals: $\leq24$, $(24,48]$, $(48,72]$, $(72,120]$, $(120,168]$ and $>168$ hours. ICU readmission prediction was formulated as a five-class classification task according to the interval between ICU discharge and the subsequent ICU admission: within 48 hours, 48 hours to 7 days, 7--14 days, 14--30 days and no readmission within 30 days. 

For disease phenotyping, we mapped diagnostic records from the source databases to 42 standardised disease phenotypes. Each phenotype was assigned an independent binary label indicating whether the corresponding disease was documented during the associated hospitalisation. Multiple phenotypes could coexist within the same ICU stay. Labels that could not be reliably determined from the available diagnostic information were treated as unknown.

Procedure prediction and medication prediction covered 3 procedure types and 86 medication classes, respectively, each represented by an independent binary label. Both prediction settings included ICU stays exceeding 72 hours. Prediction targets were derived from clinical records between 48 and 168 hours after ICU admission or until ICU discharge, whichever occurred first. Procedure labels were derived from documented discrete clinical procedures, excluding continuous treatments. Medication labels were derived from newly issued prescription orders and categorised according to Level 3 of the Anatomical Therapeutic Chemical (ATC) classification system. A positive label indicated that the corresponding procedure or medication prescription occurred at least once within the prediction window. Negative labels were assigned only when sufficient recording coverage and temporal information were available. Otherwise, labels were treated as unknown.

\subsection{Implementation details}

DeepEHR uses fixed 768-dimensional BioLORD-2023 embeddings for clinical event types and generates 768-dimensional ICU stay representations. Each attention module consists of three self-attention layers with six attention heads and four learnable query tokens. Each attention head has a dimension of 32. The time-window branch uses non-overlapping one-hour windows. For PTRA, we set $d_{\mathrm{pos}}=12$ and $d_{\mathrm{time}}=20$, with rotation periods $T_k$ of $\{0.25,0.5,1,2,4,6,12,24,48,96\}$ hours. During pretraining, the temporal cutoff is randomly selected between 8 and 40 hours, with a maximum of eight observation types and 24 forecasting targets sampled per ICU stay. The probabilistic forecasting head uses three Gaussian components, and the clipping bounds are set to $L=-3$ and $U=3$. DeepEHR is pretrained for 100 epochs with a batch size of 64 using the AdamW optimiser, with a peak learning rate of $10^{-4}$ and a weight decay of $10^{-4}$. A cosine annealing learning rate schedule with a five-epoch warmup is employed.

For downstream clinical tasks, we use task-specific prediction heads, each consisting of a two-layer multilayer perceptron (MLP) with a hidden dimension of 256 and a dropout rate of 0.2. The output dimension is determined by the corresponding clinical task. Binary cross-entropy loss is used for mortality prediction, cross-entropy loss for length-of-stay and ICU readmission prediction, and masked binary cross-entropy loss for disease phenotyping, procedure prediction and medication prediction, with unknown labels excluded from loss computation. All prediction heads are independently trained using the AdamW optimiser with a learning rate of $10^{-3}$, a weight decay of $10^{-4}$ and a batch size of 256. Early stopping is based on validation loss.

\section{Data availability}
The raw data from MIMIC-III, MIMIC-IV, eICU, HiRID, SICdb, INSPIRE and NWICU are available through PhysioNet (\url{https://physionet.org/}), subject to the respective research credentialing requirements and data use agreements. The EHRSHOT dataset is available through Stanford University (\url{https://som-shahlab.github.io/ehrshot-website/}), subject to an access application and acceptance of its research data use agreement. The complete data preprocessing and harmonisation code and scripts for constructing HarmoICU are available at \url{https://github.com/YXNTU/DeepEHR}.

\section{Code availability}
The source code for DeepEHR, including model implementation,
self-supervised pretraining, downstream task adaptation and
evaluation, together with the pretrained model weights, is
publicly available at \url{https://github.com/YXNTU/DeepEHR}.
The pretrained model weights are also available through
Hugging Face at \url{https://huggingface.co/YXNTU/DeepEHR}.

\clearpage

\appendix

\bibliography{sn-bibliography}

\end{document}


\begingroup
\small
\setlength{\tabcolsep}{4pt}
\renewcommand{\arraystretch}{1.1}

\begin{longtable}{
    @{}
    >{\raggedright\arraybackslash}p{0.27\linewidth}
    >{\raggedright\arraybackslash}p{0.51\linewidth}
    >{\raggedright\arraybackslash}p{\dimexpr0.22\linewidth-4\tabcolsep\relax}
    @{}
}

\caption{Harmonised clinical event types in HarmoICU.}
\label{tab:supp_event_types}\\

\toprule
Event category & Harmonised event name & Unit \\
\midrule
\endfirsthead

\toprule
Event category & Harmonised event name & Unit \\
\midrule
\endhead

\midrule
\endfoot

\bottomrule
\endlastfoot

Observation & Alkaline Phosphatase & IU/L \\
Observation & Anion Gap & mEq/L \\
Observation & Aspartate Aminotransferase & IU/L \\
Observation & Bicarbonate & mEq/L \\
Observation & Bilirubin & mg/dL \\
Observation & Total Calcium & mg/dL \\
Observation & Chloride & mEq/L \\
Observation & Creatinine & mg/dL \\
Observation & Glucose & mg/dL \\
Observation & Magnesium & mg/dL \\
Observation & Phosphate & mg/dL \\
Observation & Potassium & mEq/L \\
Observation & Sodium & mEq/L \\
Observation & Troponin I & \\
Observation & Blood Urea Nitrogen & mg/dL \\
Observation & Basophils (Percentage) & \% \\
Observation & Eosinophils (Percentage) & \% \\
Observation & Hematocrit & \% \\
Observation & Hemoglobin & g/dL \\
Observation & Lymphocytes (Percentage) & \% \\
Observation & Monocytes (Percentage) & \% \\
Observation & Neutrophils (Percentage) & \% \\
Observation & Platelets & $10^3/\mu$L \\
Observation & Red Blood Cell Distribution Width & \% \\
Observation & Red Blood Cell (Count) & $10^6/\mu$L \\
Observation & White Blood Cells (Count) & $10^3/\mu$L \\
Observation & Partial Thromboplastin Time & s \\
Observation & Base Excess & mEq/L \\
Observation & Ionized Calcium & mmol/L \\
Observation & Lactate & mmol/L \\
Observation & Arterial Partial Pressure of Carbon Dioxide & mmHg \\
Observation & pH & pH units \\
Observation & Creatine Kinase & IU/L \\
Observation & International Normalized Ratio & \\
Observation & Alanine Aminotransferase & IU/L \\
Observation & Albumin & g/dL \\
Observation & Amylase & IU/L \\
Observation & Lipase & IU/L \\
Observation & Uric Acid & mg/dL \\
Observation & Fibrinogen & mg/dL \\
Observation & Osmolality & mOsm/kg \\
Observation & Ketone & \\
Observation & Specific Gravity, Urine & \\
Observation & Vancomycin & $\mu$g/mL \\
Observation & Lactate Dehydrogenase & IU/L \\
Observation & Globulin & g/dL \\
Observation & Total Protein, Blood/Serum & g/dL \\
Observation & Hemoglobin A1c & \% \\
Observation & HDL Cholesterol & mg/dL \\
Observation & LDL Cholesterol & mg/dL \\
Observation & Total Cholesterol & mg/dL \\
Observation & Triglycerides & mg/dL \\
Observation & Troponin T & \\
Observation & Eosinophils (Count) & cells/$\mu$L \\
Observation & Oxygen Saturation & \% \\
Observation & Ammonia & $\mu$mol/L \\
Observation & Nucleated Red Blood Cells (Percentage) & \% \\
Observation & Cortisol & $\mu$g/dL \\
Observation & Carboxyhemoglobin & \% \\
Observation & C-Reactive Protein & mg/L \\
Observation & Benzodiazepine & \\
Observation & Ferritin & ng/mL \\
Observation & Iron & $\mu$g/dL \\
Observation & Transferrin & mg/dL \\
Observation & Immunoglobulin G & mg/dL \\
Observation & Lymphocytes (Count) & cells/$\mu$L \\
Observation & Gamma-Glutamyl Transferase & IU/L \\
Observation & Free Thyroxine & ng/dL \\
Observation & Immunoglobulin A & mg/dL \\
Observation & Immunoglobulin M & mg/dL \\
Observation & Fraction of Inspired Oxygen & \% \\
Observation & Arterial Partial Pressure of Oxygen & mmHg \\
Observation & Heart Rate & beats/min \\
Observation & Systolic Blood Pressure & mmHg \\
Observation & Diastolic Blood Pressure & mmHg \\
Observation & Mean Arterial Pressure & mmHg \\
Observation & Respiratory Rate & breaths/min \\
Observation & Positive End-Expiratory Pressure & cmH$_2$O \\
Observation & Temperature & $^{\circ}$C \\
Observation & Mean Airway Pressure & cmH$_2$O \\
Observation & Apnea & s \\
Observation & Peak Inspiratory Pressure & cmH$_2$O \\
Observation & Plateau Pressure & cmH$_2$O \\
Observation & Weight & kg \\
Observation & Height & cm \\
Observation & Venous Partial Pressure of Carbon Dioxide & mmHg \\
Observation & Venous Partial Pressure of Oxygen & mmHg \\
Observation & Central Venous Pressure & mmHg \\
Observation & Glasgow Coma Scale Eye Opening & \\
Observation & Glasgow Coma Scale Total & points \\
Observation & Glasgow Coma Scale Motor Response & \\
Observation & Glasgow Coma Scale Verbal Response & \\
Observation & Bowel Sounds & \\
Observation & Stool Guaiac & \\
Observation & Pupil Size Right & mm \\
Observation & Pupillary Response Right & \\
Observation & Capillary Refill Time & \\
Observation & Pupillary Response Left & \\
Observation & Pupil Size Left & mm \\
Observation & Richmond Agitation-Sedation Scale & \\
Observation & Delirium Scale Score & \\
Observation & Braden Sensory Perception & \\
Observation & Braden Moisture & \\
Observation & Braden Activity & \\
Observation & Braden Mobility & \\
Observation & Braden Nutrition & \\
Observation & Braden Friction and Shear & \\

\midrule

Medication & Insulin Regular Human & \\
Medication & Insulin NPH Human & \\
Medication & Insulin Lispro & \\
Medication & Potassium Chloride & \\
Medication & Midazolam & \\
Medication & Fentanyl & \\
Medication & Furosemide & \\
Medication & Propofol & \\
Medication & Insulin Glargine & \\
Medication & Norepinephrine & \\
Medication & Vasopressin & \\
Medication & Heparin & \\
Medication & Hydralazine & \\
Medication & Lorazepam & \\
Medication & Haloperidol & \\
Medication & Thiamine & \\
Medication & Morphine & \\
Medication & Dopamine & \\
Medication & Metoprolol & \\
Medication & Nitroglycerin & \\
Medication & Levofloxacin & \\
Medication & Metronidazole & \\
Medication & Sodium Bicarbonate & \\
Medication & Labetalol & \\
Medication & Phenylephrine & \\
Medication & Hydromorphone & \\
Medication & Amiodarone & \\
Medication & Vancomycin & \\
Medication & Folic Acid & \\
Medication & Milrinone & \\
Medication & Dobutamine & \\
Medication & Esmolol & \\
Medication & Azithromycin & \\
Medication & Cisatracurium & \\
Medication & Famotidine & \\
Medication & Octreotide & \\
Medication & Magnesium Sulfate & \\
Medication & Ciprofloxacin & \\
Medication & Nitroprusside & \\
Medication & Ketamine & \\
Medication & Dexmedetomidine & \\
Medication & Meropenem & \\
Medication & Epinephrine & \\
Medication & Acyclovir & \\
Medication & Clindamycin & \\
Medication & Piperacillin + Tazobactam & \\
Medication & Nafcillin & \\
Medication & Argatroban & \\
Medication & Linezolid & \\
Medication & Gentamicin & \\
Medication & Fluconazole & \\
Medication & Penicillin G & \\
Medication & Mannitol & \\
Medication & Micafungin & \\
Medication & Piperacillin & \\
Medication & Cefepime & \\
Medication & Cefazolin & \\
Medication & Acetaminophen & \\
Medication & Eptifibatide & \\
Medication & Calcium Gluconate & \\
Medication & Atracurium & \\
Medication & Nesiritide & \\
Medication & Lepirudin & \\
Medication & Levetiracetam & \\
Medication & Rocuronium & \\
Medication & Ceftriaxone & \\
Medication & Acetylcysteine & \\
Medication & Ceftazidime & \\
Medication & Doxycycline & \\
Medication & Ampicillin & \\
Medication & Daptomycin & \\
Medication & Nicardipine & \\
Medication & Diltiazem & \\
Medication & Bumetanide & \\
Medication & Pantoprazole & \\
Medication & Lidocaine & \\
Medication & Ipratropium & \\
Medication & Cefuroxime & \\
Medication & Metamizole & \\
Medication & Clonidine & \\
Medication & Albuterol & \\
Medication & Aspirin & \\
Medication & Urapidil & \\
Medication & Captopril & \\
Medication & Insulin Aspart & \\
Medication & Amoxicillin + Clavulanic Acid & \\
Medication & Potassium Phosphate & \\
Medication & Hydrocortisone & \\
Medication & Phenytoin & \\
Medication & Calcium Chloride & \\
Medication & Nimodipine & \\
Medication & Clonazepam & \\
Medication & Aminophylline & \\
Medication & Remifentanil & \\
Medication & Thiopental & \\
Medication & Levosimendan & \\
Medication & Iloprost & \\

\midrule

Procedure & Endotracheal Intubation & \\
Procedure & Endotracheal Extubation & \\
Procedure & Pleural Drainage With Device & \\
Procedure & Tracheostomy Creation & \\
Procedure & Gastrostomy Tube Insertion & \\
Procedure & External Ventricular Drain Placement & \\
Procedure & Intracranial Pressure Monitor Insertion & \\
Procedure & Temporary Cardiac Pacing Device Insertion & \\
Procedure & Pleural Drain Removal & \\
Procedure & Pericardial Drainage Catheter Removal & \\
Procedure & Nasal Enteral Tube Insertion & \\
Procedure & Arterial Line Insertion & \\
Procedure & Midline Catheter Insertion & \\
Procedure & Urinary Foley Catheter Insertion & \\
Procedure & Central Venous Access Catheter Insertion & \\
Procedure & Temporary Cardiac Pacing Wire Removal & \\

\midrule

Continuous treatment & Invasive Mechanical Ventilation & h \\
Continuous treatment & Hemodialysis Treatment & h \\
Continuous treatment & Peritoneal Dialysis Treatment & h \\
Continuous treatment & Continuous Renal Replacement Therapy & h \\
Continuous treatment & Noninvasive Ventilatory Support & h \\
Continuous treatment & Therapeutic Plasma Exchange & h \\

\end{longtable}
\endgroup

\begingroup
\small
\setlength{\tabcolsep}{3pt}
\renewcommand{\arraystretch}{1.1}

\newcommand{\stTwoTarget}[1]{%
    \multicolumn{2}{
        >{\raggedright\arraybackslash}
        p{\dimexpr\linewidth-17em-6\tabcolsep\relax}
    }{#1}%
}

\begin{longtable}{
    @{}
    >{\raggedleft\arraybackslash}p{3em}
    >{\raggedright\arraybackslash}p{4em}
    >{\raggedright\arraybackslash}
    p{\dimexpr\linewidth-21em-8\tabcolsep\relax}
    >{\raggedleft\arraybackslash}p{7em}
    >{\raggedleft\arraybackslash}p{7em}
    @{}
}

\caption{Definitions and label distributions of 134 clinical tasks.}
\label{tab:supp_clinical_tasks}\\

\toprule
Task & \multicolumn{2}{l}{Prediction target or outcome category}
& Training, $n$ (\%) & Test, $n$ (\%) \\
\midrule
\endfirsthead

\toprule
Task & \multicolumn{2}{l}{Prediction target or outcome category}
& Training, $n$ (\%) & Test, $n$ (\%) \\
\midrule
\endhead

\midrule
\endfoot

\bottomrule
\endlastfoot


\multicolumn{5}{@{}l}{A. Clinical outcome prediction} \\
\midrule

1 & \stTwoTarget{In-hospital mortality}
& & \\*
  & \stTwoTarget{\quad Survival}
& 130,370 (87.3) & 32,378 (87.4) \\
  & \stTwoTarget{\quad In-hospital death}
& 18,971 (12.7) & 4,651 (12.6) \\

\addlinespace[3pt]

2 & \stTwoTarget{Remaining ICU length of stay}
& & \\*
  & \stTwoTarget{\quad $\leq 24$ h}
& 44,220 (35.5) & 10,898 (35.4) \\
  & \stTwoTarget{\quad 24--48 h}
& 24,314 (19.5) & 6,014 (19.5) \\
  & \stTwoTarget{\quad 48--72 h}
& 14,534 (11.7) & 3,683 (11.9) \\
  & \stTwoTarget{\quad 72--120 h}
& 15,766 (12.7) & 3,832 (12.4) \\
  & \stTwoTarget{\quad 120--168 h}
& 8,097 (6.5) & 1,999 (6.5) \\
  & \stTwoTarget{\quad $>168$ h}
& 17,458 (14.0) & 4,395 (14.3) \\

\addlinespace[3pt]

3 & \stTwoTarget{ICU readmission}
& & \\*
  & \stTwoTarget{\quad $\leq 48$ h}
& 9,113 (18.2) & 2,314 (18.4) \\
  & \stTwoTarget{\quad 48 h--7 d}
& 8,418 (16.8) & 2,111 (16.8) \\
  & \stTwoTarget{\quad 7--14 d}
& 4,473 (8.9) & 1,101 (8.8) \\
  & \stTwoTarget{\quad 14--30 d}
& 4,399 (8.8) & 1,088 (8.7) \\
  & \stTwoTarget{\quad No readmission within 30 d}
& 23,579 (47.2) & 5,932 (47.3) \\


\midrule
\multicolumn{5}{@{}l}{B. Disease phenotyping} \\
\midrule

4 & \stTwoTarget{Acute myocardial infarction}
& 22,240 (6.8) & 5,689 (6.9) \\

5 & \stTwoTarget{Acute posthemorrhagic anemia}
& 21,783 (6.6) & 5,438 (6.6) \\

6 & \stTwoTarget{Anemia and nutritional deficiencies}
& 45,803 (13.9) & 11,201 (13.6) \\

7 & \stTwoTarget{Aortic and peripheral arterial embolism or thrombosis}
& 2,273 (0.7) & 577 (0.7) \\

8 & \stTwoTarget{Aortic, peripheral and visceral artery aneurysms}
& 9,499 (2.9) & 2,342 (2.8) \\

9 & \stTwoTarget{Cancer or malignancy}
& 28,363 (8.6) & 6,961 (8.5) \\

10 & \stTwoTarget{Cancer of pancreas}
& 1,451 (0.4) & 383 (0.5) \\

11 & \stTwoTarget{Cardiac arrhythmias and conduction disorders}
& 74,532 (22.6) & 18,730 (22.8) \\

12 & \stTwoTarget{Cerebrovascular disease}
& 25,969 (7.9) & 6,450 (7.8) \\

13 & \stTwoTarget{Chronic airway disease}
& 41,005 (12.5) & 10,194 (12.4) \\

14 & \stTwoTarget{Chronic ischemic heart disease and heart failure}
& 75,915 (23.0) & 18,896 (23.0) \\

15 & \stTwoTarget{Coagulation and thromboembolic disorders}
& 37,541 (11.4) & 9,392 (11.4) \\

16 & \stTwoTarget{Diabetes mellitus}
& 44,345 (13.5) & 11,081 (13.5) \\

17 & \stTwoTarget{Diseases of white blood cells}
& 14,607 (4.4) & 3,752 (4.6) \\

18 & \stTwoTarget{Disorders of lipid metabolism}
& 50,007 (15.2) & 12,692 (15.4) \\

19 & \stTwoTarget{Diverticulosis and diverticulitis}
& 3,995 (1.2) & 1,007 (1.2) \\

20 & \stTwoTarget{Epilepsy and convulsions}
& 15,966 (4.8) & 3,987 (4.8) \\

21 & \stTwoTarget{Fluid and electrolyte disorders}
& 66,036 (20.1) & 16,484 (20.0) \\

22 & \stTwoTarget{Gastrointestinal hemorrhage}
& 19,137 (5.8) & 4,753 (5.8) \\

23 & \stTwoTarget{Hyperplasia of prostate}
& 7,506 (2.3) & 1,843 (2.2) \\

24 & \stTwoTarget{Hypertension}
& 94,231 (28.6) & 23,484 (28.5) \\

25 & \stTwoTarget{Intestinal obstruction without hernia}
& 6,979 (2.1) & 1,677 (2.0) \\

26 & \stTwoTarget{Liver and biliary disease}
& 29,122 (8.8) & 7,251 (8.8) \\

27 & \stTwoTarget{Mental and cognitive disorders}
& 47,712 (14.5) & 12,020 (14.6) \\

28 & \stTwoTarget{Occlusion or stenosis of precerebral arteries}
& 3,559 (1.1) & 879 (1.1) \\

29 & \stTwoTarget{Osteoporosis}
& 4,846 (1.5) & 1,210 (1.5) \\

30 & \stTwoTarget{Pancreatic disorders (excluding diabetes)}
& 5,045 (1.5) & 1,226 (1.5) \\

31 & \stTwoTarget{Paralysis}
& 6,282 (1.9) & 1,543 (1.9) \\

32 & \stTwoTarget{Parkinson's disease}
& 1,626 (0.5) & 426 (0.5) \\

33 & \stTwoTarget{Peripheral vascular disease and gangrene}
& 12,232 (3.7) & 3,090 (3.8) \\

34 & \stTwoTarget{Pneumonia}
& 36,119 (11.0) & 9,062 (11.0) \\

35 & \stTwoTarget{Regional enteritis and ulcerative colitis}
& 2,053 (0.6) & 488 (0.6) \\

36 & \stTwoTarget{Renal disease}
& 74,229 (22.5) & 18,566 (22.6) \\

37 & \stTwoTarget{Respiratory failure}
& 69,061 (21.0) & 17,180 (20.9) \\

38 & \stTwoTarget{Rheumatoid arthritis and related disease}
& 2,446 (0.7) & 614 (0.7) \\

39 & \stTwoTarget{Sepsis and shock}
& 53,933 (16.4) & 13,422 (16.3) \\

40 & \stTwoTarget{Skin and soft tissue infection or ulcer}
& 13,981 (4.2) & 3,500 (4.3) \\

41 & \stTwoTarget{Structural heart disease}
& 32,833 (10.0) & 8,241 (10.0) \\

42 & \stTwoTarget{Substance and alcohol-related disorders}
& 26,642 (8.1) & 6,666 (8.1) \\

43 & \stTwoTarget{Thyroid disorders}
& 20,869 (6.3) & 5,198 (6.3) \\

44 & \stTwoTarget{Upper gastrointestinal disease}
& 30,479 (9.3) & 7,667 (9.3) \\

45 & \stTwoTarget{Urinary tract infections}
& 24,759 (7.5) & 6,064 (7.4) \\


\midrule
\multicolumn{5}{@{}l}{C. Procedure prediction} \\
\midrule

46 & \stTwoTarget{Endotracheal intubation}
& 1,992 (12.8) & 554 (14.4) \\

47 & \stTwoTarget{Pleural drainage with device}
& 246 (1.8) & 64 (1.9) \\

48 & \stTwoTarget{Nasal enteral tube insertion}
& 172 (1.4) & 52 (1.7) \\


\midrule
\multicolumn{5}{@{}l}{D. Medication prediction} \\
\midrule
Task & ATC3 & Medication class
& Training, $n$ (\%) & Test, $n$ (\%) \\
\midrule

49 & A02A
& Antacids
& 1,945 (3.0) & 456 (2.9) \\

50 & A02B
& Drugs for peptic ulcer and gastro-oesophageal reflux disease (GORD)
& 15,998 (25.0) & 3,907 (24.7) \\

51 & A03A
& Drugs for functional gastrointestinal disorders
& 2,146 (3.3) & 502 (3.2) \\

52 & A03F
& Propulsives
& 3,343 (5.2) & 811 (5.1) \\

53 & A04A
& Antiemetics and antinauseants
& 6,340 (9.9) & 1,575 (9.9) \\

54 & A05A
& Bile therapy
& 28 ($<0.1$) & 7 ($<0.1$) \\

55 & A07A
& Intestinal antiinfectives
& 1,051 (1.6) & 282 (1.8) \\

56 & A07D
& Antipropulsives
& 281 (0.4) & 62 (0.4) \\

57 & A09A
& Digestives, including enzymes
& 91 (0.1) & 19 (0.1) \\

58 & A10B
& Blood glucose lowering drugs, excluding insulins
& 179 (0.3) & 45 (0.3) \\

59 & A11C
& Vitamin A and D, including combinations of the two
& 320 (0.5) & 78 (0.5) \\

60 & A11D
& Vitamin B1, plain and in combination with vitamin B6 and B12
& 2,728 (4.2) & 722 (4.5) \\

61 & A11G
& Ascorbic acid (vitamin C), including combinations
& 467 (0.7) & 123 (0.8) \\

62 & A11H
& Other plain vitamin preparations
& 40 ($<0.1$) & 10 ($<0.1$) \\

63 & A12A
& Calcium
& 954 (1.5) & 219 (1.4) \\

64 & A12C
& Other mineral supplements
& 1,637 (2.5) & 361 (2.3) \\

65 & B01A
& Antithrombotic agents
& 25,142 (39.1) & 6,268 (39.5) \\

66 & B02B
& Vitamin K and other hemostatics
& 1,977 (3.1) & 496 (3.1) \\

67 & B03A
& Iron preparations
& 770 (1.2) & 200 (1.3) \\

68 & B03B
& Vitamin B12 and folic acid
& 2,198 (3.4) & 562 (3.5) \\

69 & B05B
& Intravenous solutions
& 3,111 (4.8) & 799 (5.0) \\

70 & B05X
& Intravenous solution additives
& 33,309 (52.2) & 8,154 (51.8) \\

71 & C01A
& Cardiac glycosides
& 2,091 (3.2) & 486 (3.0) \\

72 & C01B
& Antiarrhythmics, class I and III
& 5,611 (8.7) & 1,382 (8.7) \\

73 & C01C
& Cardiac stimulants excluding cardiac glycosides
& 8,863 (13.9) & 2,195 (13.9) \\

74 & C01D
& Vasodilators used in cardiac diseases
& 1,631 (2.5) & 409 (2.6) \\

75 & C02A
& Antiadrenergic agents, centrally acting
& 1,221 (1.9) & 305 (1.9) \\

76 & C02C
& Antiadrenergic agents, peripherally acting
& 71 (0.1) & 10 ($<0.1$) \\

77 & C02D
& Agents acting on arteriolar smooth muscle
& 8,195 (12.7) & 2,041 (12.9) \\

78 & C03A
& Low-ceiling diuretics, thiazides
& 598 (0.9) & 152 (1.0) \\

79 & C03C
& High-ceiling diuretics
& 25,864 (40.2) & 6,333 (39.9) \\

80 & C03D
& Aldosterone antagonists and other potassium-sparing agents
& 858 (1.3) & 217 (1.4) \\

81 & C07A
& Beta blocking agents
& 20,804 (32.4) & 5,170 (32.6) \\

82 & C08C
& Selective calcium channel blockers with mainly vascular effects
& 4,243 (6.6) & 1,018 (6.4) \\

83 & C08D
& Selective calcium channel blockers with direct cardiac effects
& 3,207 (5.0) & 780 (4.9) \\

84 & C09A
& ACE inhibitors, plain
& 4,301 (6.7) & 1,058 (6.6) \\

85 & C09C
& Angiotensin II receptor blockers (ARBs), plain
& 597 (0.9) & 136 (0.9) \\

86 & C10A
& Lipid modifying agents, plain
& 3,698 (5.7) & 910 (5.7) \\

87 & D06A
& Antibiotics for topical use
& 1,035 (1.6) & 229 (1.4) \\

88 & D08A
& Antiseptics and disinfectants
& 3,904 (6.0) & 962 (6.0) \\

89 & G04B
& Urologicals
& 98 (0.2) & 27 (0.2) \\

90 & G04C
& Drugs used in benign prostatic hypertrophy
& 991 (1.5) & 227 (1.4) \\

91 & H01B
& Posterior pituitary lobe hormones
& 1,488 (2.3) & 344 (2.2) \\

92 & H01C
& Hypothalamic hormones
& 231 (0.4) & 65 (0.4) \\

93 & H02A
& Corticosteroids for systemic use, plain
& 6,982 (10.8) & 1,705 (10.7) \\

94 & H03A
& Thyroid preparations
& 2,054 (3.2) & 522 (3.3) \\

95 & H04A
& Glycogenolytic hormones
& 4,015 (6.3) & 1,033 (6.5) \\

96 & H05B
& Anti-parathyroid agents
& 41 ($<0.1$) & 6 ($<0.1$) \\

97 & J01A
& Tetracyclines
& 197 (0.3) & 52 (0.3) \\

98 & J01C
& Beta-lactam antibacterials, penicillins
& 4,258 (6.6) & 1,076 (6.8) \\

99 & J01D
& Other beta-lactam antibacterials
& 9,576 (14.9) & 2,399 (15.2) \\

100 & J01E
& Sulfonamides and trimethoprim
& 483 (0.7) & 134 (0.8) \\

101 & J01F
& Macrolides, lincosamides and streptogramins
& 1,077 (1.7) & 266 (1.7) \\

102 & J01G
& Aminoglycoside antibacterials
& 34 ($<0.1$) & 7 ($<0.1$) \\

103 & J01M
& Quinolone antibacterials
& 2,390 (3.7) & 650 (4.1) \\

104 & J01X
& Other antibacterials
& 14,182 (22.1) & 3,533 (22.4) \\

105 & J02A
& Antimycotics for systemic use
& 628 (1.0) & 144 (0.9) \\

106 & L03A
& Immunostimulants
& 44 ($<0.1$) & 13 ($<0.1$) \\

107 & L04A
& Immunosuppressants
& 1,004 (1.6) & 226 (1.4) \\

108 & M01A
& Antiinflammatory and antirheumatic products, non-steroids
& 1,711 (2.6) & 413 (2.6) \\

109 & M02A
& Topical products for joint and muscular pain
& 20 ($<0.1$) & 1 ($<0.1$) \\

110 & M03A
& Muscle relaxants, peripherally acting agents
& 1,535 (2.4) & 338 (2.1) \\

111 & M03B
& Muscle relaxants, centrally acting agents
& 349 (0.5) & 84 (0.5) \\

112 & M04A
& Antigout preparations
& 595 (0.9) & 135 (0.8) \\

113 & N01A
& Anesthetics, general
& 14,645 (22.9) & 3,647 (23.1) \\

114 & N01B
& Anesthetics, local
& 6,711 (10.4) & 1,674 (10.5) \\

115 & N03A
& Antiepileptics
& 4,635 (7.2) & 1,159 (7.3) \\

116 & N04A
& Anticholinergic agents
& 9 ($<0.1$) & 3 ($<0.1$) \\

117 & N04B
& Dopaminergic agents
& 48 ($<0.1$) & 13 ($<0.1$) \\

118 & N05A
& Antipsychotics
& 8,513 (13.2) & 2,101 (13.2) \\

119 & N05B
& Anxiolytics
& 10,416 (16.2) & 2,647 (16.7) \\

120 & N05C
& Hypnotics and sedatives
& 12,554 (19.6) & 3,029 (19.1) \\

121 & N06A
& Antidepressants
& 3,075 (4.8) & 761 (4.8) \\

122 & N06B
& Psychostimulants, agents used for ADHD and nootropics
& 11 ($<0.1$) & 3 ($<0.1$) \\

123 & N06D
& Anti-dementia drugs
& 41 ($<0.1$) & 14 ($<0.1$) \\

124 & N07B
& Drugs used in addictive disorders
& 583 (0.9) & 132 (0.8) \\

125 & P01A
& Agents against amoebiasis and other protozoal diseases
& 135 (0.2) & 36 (0.2) \\

126 & P01B
& Antimalarials
& 39 ($<0.1$) & 14 ($<0.1$) \\

127 & R03D
& Other systemic drugs for obstructive airway diseases
& 80 (0.1) & 19 (0.1) \\

128 & R05C
& Expectorants, excluding combinations with cough suppressants
& 1,373 (2.1) & 363 (2.3) \\

129 & R05D
& Cough suppressants, excluding combinations with expectorants
& 242 (0.4) & 73 (0.5) \\

130 & R06A
& Antihistamines for systemic use
& 2,888 (4.5) & 699 (4.4) \\

131 & S01E
& Antiglaucoma preparations and miotics
& 163 (0.3) & 45 (0.3) \\

132 & V03A
& All other therapeutic products
& 1,663 (2.6) & 406 (2.5) \\

133 & V08A
& X-ray contrast media, iodinated
& 814 (1.3) & 208 (1.3) \\

134 & V08B
& X-ray contrast media, non-iodinated
& 541 (0.8) & 118 (0.7) \\
\end{longtable}
\endgroup

\begin{landscape}
\begingroup
\fontsize{7}{8.6}\selectfont
\setlength{\tabcolsep}{2pt}
\renewcommand{\arraystretch}{1.10}
\setlength{\LTcapwidth}{\linewidth}

\newcommand{\phA}[2]{\mbox{#1$\pm$#2}}
\newcommand{\phBest}[2]{\mbox{\bfseries\boldmath #1$\pm$#2}}

\newlength{\phWidth}
\settowidth{\phWidth}{\phBest{88.88}{8.88}}

\newcommand{\phFit}[1]{%
    \resizebox{\phWidth}{!}{\shortstack{#1}}%
}

\newcommand{\phHeader}{%
Disease phenotype
& \shortstack{Clinical\\Longformer}
& MedBERT
& MEME
& \phFit{BioClinical\\ModernBERT}
& CLMBR
& MOTOR
& \phFit{Context Clues\\GPT}
& \phFit{Context Clues\\Mamba}
& DeepEHR \\
}

\begin{longtable}{
    @{}
    >{\raggedright\arraybackslash}
    p{\dimexpr\linewidth-9\phWidth-18\tabcolsep\relax}
    *{9}{>{\centering\arraybackslash}p{\phWidth}}
    @{}
}

\caption{Predictive performance of DeepEHR and eight EHR
foundation models across 42 disease phenotypes.}
\label{tab:supp_phenotyping}\\

\toprule
\phHeader
\midrule
\endfirsthead

\toprule
\phHeader
\midrule
\endhead

\midrule
\endfoot

\bottomrule
\multicolumn{10}{@{}p{\linewidth}@{}}{%
Values are AUROC (\%), reported as the mean $\pm$ s.d.
across five random seeds.
Bold values indicate the highest mean AUROC in each row.
}\\
\endlastfoot

Acute myocardial infarction
& \phA{82.91}{0.08}
& \phA{86.11}{0.22}
& \phA{82.01}{0.48}
& \phA{83.31}{2.10}
& \phA{84.27}{0.12}
& \phA{76.71}{0.54}
& \phA{85.58}{0.13}
& \phA{83.46}{0.15}
& \phBest{90.12}{0.10} \\

Acute posthemorrhagic anemia
& \phA{88.79}{0.05}
& \phA{89.75}{0.06}
& \phA{87.52}{0.29}
& \phA{88.00}{1.56}
& \phA{88.17}{0.05}
& \phA{85.98}{0.30}
& \phA{90.38}{0.05}
& \phA{89.16}{0.05}
& \phBest{93.13}{0.06} \\

Anemia and nutritional deficiencies
& \phA{87.66}{0.03}
& \phA{88.39}{0.09}
& \phA{86.48}{0.30}
& \phA{86.92}{0.74}
& \phA{86.34}{0.08}
& \phA{83.78}{0.24}
& \phA{87.40}{0.11}
& \phA{86.30}{0.10}
& \phBest{90.69}{0.05} \\

Aortic and peripheral arterial embolism or thrombosis
& \phA{78.98}{0.21}
& \phA{80.42}{0.45}
& \phA{76.65}{1.01}
& \phA{76.72}{2.35}
& \phA{79.12}{0.15}
& \phA{71.77}{0.64}
& \phA{81.63}{0.17}
& \phA{79.58}{0.17}
& \phBest{84.98}{0.52} \\

Aortic, peripheral and visceral artery aneurysms
& \phA{79.10}{0.12}
& \phA{80.94}{0.16}
& \phA{78.47}{0.38}
& \phA{79.13}{1.39}
& \phA{76.90}{0.18}
& \phA{75.72}{0.31}
& \phA{78.43}{0.17}
& \phA{76.35}{0.13}
& \phBest{83.83}{0.16} \\

Cancer or malignancy
& \phA{75.24}{0.07}
& \phA{77.47}{0.11}
& \phA{74.69}{0.37}
& \phA{74.72}{1.50}
& \phA{75.08}{0.05}
& \phA{72.57}{0.37}
& \phA{76.21}{0.14}
& \phA{73.70}{0.18}
& \phBest{81.02}{0.11} \\

Cancer of pancreas
& \phA{80.23}{0.34}
& \phA{84.33}{0.24}
& \phA{79.25}{0.59}
& \phA{79.15}{3.15}
& \phA{83.28}{0.42}
& \phA{79.99}{0.35}
& \phA{85.59}{0.30}
& \phA{81.88}{0.46}
& \phBest{90.33}{0.45} \\

Cardiac arrhythmias and conduction disorders
& \phA{78.85}{0.06}
& \phA{81.52}{0.08}
& \phA{78.63}{0.34}
& \phA{79.26}{1.43}
& \phA{77.72}{0.07}
& \phA{79.21}{0.16}
& \phA{77.93}{0.15}
& \phA{76.52}{0.05}
& \phBest{84.04}{0.10} \\

Cerebrovascular disease
& \phA{82.16}{0.15}
& \phA{84.55}{0.10}
& \phA{79.64}{0.59}
& \phA{81.30}{2.56}
& \phA{79.61}{0.06}
& \phA{76.59}{0.50}
& \phA{81.62}{0.04}
& \phA{79.25}{0.18}
& \phBest{87.96}{0.07} \\

Chronic airway disease
& \phA{74.50}{0.09}
& \phA{76.15}{0.10}
& \phA{73.43}{0.27}
& \phA{73.69}{1.40}
& \phA{74.46}{0.07}
& \phA{73.32}{0.41}
& \phA{75.78}{0.09}
& \phA{73.60}{0.05}
& \phBest{81.37}{0.09} \\

Chronic ischemic heart disease and heart failure
& \phA{83.85}{0.06}
& \phA{86.30}{0.04}
& \phA{83.43}{0.28}
& \phA{83.97}{1.58}
& \phA{83.83}{0.07}
& \phA{82.80}{0.23}
& \phA{84.71}{0.05}
& \phA{83.17}{0.06}
& \phBest{88.90}{0.07} \\

Coagulation and thromboembolic disorders
& \phA{83.89}{0.04}
& \phA{85.04}{0.10}
& \phA{83.35}{0.23}
& \phA{83.89}{0.82}
& \phA{84.22}{0.02}
& \phA{81.58}{0.18}
& \phA{85.45}{0.05}
& \phA{84.02}{0.09}
& \phBest{88.83}{0.04} \\

Diabetes mellitus
& \phA{87.53}{0.04}
& \phA{89.97}{0.05}
& \phA{88.19}{0.16}
& \phA{88.49}{1.16}
& \phA{87.25}{0.14}
& \phA{86.66}{0.28}
& \phA{88.99}{0.05}
& \phA{87.54}{0.08}
& \phBest{93.14}{0.06} \\

Diseases of white blood cells
& \phA{79.37}{0.11}
& \phA{80.21}{0.09}
& \phA{76.64}{0.63}
& \phA{77.24}{1.70}
& \phA{76.41}{0.16}
& \phA{73.77}{0.52}
& \phA{79.26}{0.18}
& \phA{77.09}{0.19}
& \phBest{84.24}{0.07} \\

Disorders of lipid metabolism
& \phA{88.15}{0.03}
& \phA{89.48}{0.04}
& \phA{87.63}{0.16}
& \phA{88.33}{0.67}
& \phA{85.49}{0.08}
& \phA{86.11}{0.15}
& \phA{86.24}{0.07}
& \phA{85.36}{0.06}
& \phBest{90.02}{0.05} \\

Diverticulosis and diverticulitis
& \phA{84.69}{0.08}
& \phA{86.34}{0.16}
& \phA{83.45}{0.28}
& \phA{84.03}{1.60}
& \phA{83.10}{0.06}
& \phA{81.19}{0.37}
& \phA{84.14}{0.09}
& \phA{82.65}{0.21}
& \phBest{88.06}{0.14} \\

Epilepsy and convulsions
& \phA{74.76}{0.14}
& \phA{77.66}{0.11}
& \phA{74.49}{0.41}
& \phA{74.81}{2.17}
& \phA{73.51}{0.16}
& \phA{73.86}{0.35}
& \phA{75.20}{0.18}
& \phA{73.07}{0.20}
& \phBest{81.45}{0.17} \\

Fluid and electrolyte disorders
& \phA{83.96}{0.05}
& \phA{85.01}{0.10}
& \phA{82.94}{0.26}
& \phA{83.58}{0.91}
& \phA{82.20}{0.05}
& \phA{80.55}{0.29}
& \phA{83.78}{0.05}
& \phA{82.41}{0.09}
& \phBest{87.47}{0.03} \\

Gastrointestinal hemorrhage
& \phA{83.90}{0.10}
& \phA{85.53}{0.11}
& \phA{81.67}{0.67}
& \phA{82.57}{2.97}
& \phA{83.99}{0.07}
& \phA{78.81}{0.53}
& \phA{86.90}{0.12}
& \phA{84.93}{0.09}
& \phBest{89.87}{0.11} \\

Hyperplasia of prostate
& \phA{90.31}{0.07}
& \phBest{94.71}{0.06}
& \phA{92.37}{0.29}
& \phA{91.45}{1.96}
& \phA{86.19}{0.16}
& \phA{87.15}{0.26}
& \phA{86.61}{0.08}
& \phA{85.35}{0.09}
& \phA{89.97}{0.07} \\

Hypertension
& \phA{85.08}{0.06}
& \phA{87.04}{0.05}
& \phA{84.54}{0.20}
& \phA{85.05}{1.21}
& \phA{82.74}{0.07}
& \phA{83.82}{0.11}
& \phA{83.41}{0.09}
& \phA{82.23}{0.10}
& \phBest{88.76}{0.07} \\

Intestinal obstruction without hernia
& \phA{79.31}{0.10}
& \phA{80.96}{0.15}
& \phA{78.05}{0.34}
& \phA{78.60}{1.20}
& \phA{77.83}{0.28}
& \phA{76.66}{0.48}
& \phA{79.59}{0.23}
& \phA{77.73}{0.18}
& \phBest{85.15}{0.25} \\

Liver and biliary disease
& \phA{83.33}{0.05}
& \phA{85.17}{0.08}
& \phA{82.57}{0.21}
& \phA{83.50}{1.31}
& \phA{85.60}{0.04}
& \phA{82.60}{0.36}
& \phA{86.24}{0.09}
& \phA{84.66}{0.11}
& \phBest{89.95}{0.09} \\

Mental and cognitive disorders
& \phA{82.35}{0.04}
& \phA{83.30}{0.05}
& \phA{81.53}{0.22}
& \phA{82.10}{0.74}
& \phA{78.50}{0.08}
& \phA{77.42}{0.31}
& \phA{80.24}{0.07}
& \phA{79.36}{0.11}
& \phBest{84.78}{0.06} \\

Occlusion or stenosis of precerebral arteries
& \phA{87.03}{0.07}
& \phA{88.97}{0.18}
& \phA{85.59}{0.42}
& \phA{86.60}{1.27}
& \phA{84.91}{0.20}
& \phA{83.52}{0.69}
& \phA{86.47}{0.25}
& \phA{84.43}{0.07}
& \phBest{91.15}{0.19} \\

Osteoporosis
& \phA{89.28}{0.10}
& \phBest{91.78}{0.06}
& \phA{89.98}{0.20}
& \phA{89.63}{1.72}
& \phA{85.90}{0.11}
& \phA{86.74}{0.25}
& \phA{85.73}{0.06}
& \phA{84.70}{0.08}
& \phA{91.11}{0.11} \\

Pancreatic disorders (excluding diabetes)
& \phA{82.29}{0.02}
& \phA{83.97}{0.16}
& \phA{81.22}{0.37}
& \phA{81.85}{1.59}
& \phA{84.36}{0.09}
& \phA{79.89}{0.44}
& \phA{86.02}{0.13}
& \phA{83.76}{0.12}
& \phBest{89.09}{0.10} \\

Paralysis
& \phA{88.69}{0.11}
& \phA{89.72}{0.06}
& \phA{87.58}{0.24}
& \phA{88.26}{0.84}
& \phA{85.36}{0.06}
& \phA{83.38}{0.31}
& \phA{87.21}{0.15}
& \phA{85.74}{0.25}
& \phBest{92.56}{0.07} \\

Parkinson's disease
& \phA{75.15}{0.32}
& \phA{81.90}{0.35}
& \phA{77.61}{0.42}
& \phA{74.85}{2.59}
& \phA{76.57}{0.36}
& \phA{80.16}{0.39}
& \phA{74.32}{0.72}
& \phA{71.65}{0.42}
& \phBest{82.61}{0.25} \\

Peripheral vascular disease and gangrene
& \phA{81.96}{0.05}
& \phA{83.62}{0.15}
& \phA{81.70}{0.17}
& \phA{81.85}{1.30}
& \phA{81.50}{0.04}
& \phA{80.33}{0.17}
& \phA{82.63}{0.08}
& \phA{81.14}{0.09}
& \phBest{86.86}{0.17} \\

Pneumonia
& \phA{78.57}{0.10}
& \phA{80.03}{0.16}
& \phA{77.02}{0.28}
& \phA{78.14}{1.41}
& \phA{77.57}{0.11}
& \phA{77.11}{0.29}
& \phA{79.24}{0.10}
& \phA{77.27}{0.10}
& \phBest{84.34}{0.08} \\

Regional enteritis and ulcerative colitis
& \phA{79.83}{0.25}
& \phA{81.01}{0.29}
& \phA{78.79}{0.34}
& \phA{78.45}{0.81}
& \phA{77.31}{0.27}
& \phA{75.17}{0.37}
& \phA{79.33}{0.18}
& \phA{77.33}{0.29}
& \phBest{83.17}{0.21} \\

Renal disease
& \phA{80.09}{0.08}
& \phA{82.63}{0.11}
& \phA{79.89}{0.22}
& \phA{80.80}{1.47}
& \phA{87.03}{0.07}
& \phA{86.08}{0.27}
& \phA{88.19}{0.05}
& \phA{86.44}{0.09}
& \phBest{92.39}{0.04} \\

Respiratory failure
& \phA{83.27}{0.08}
& \phA{84.97}{0.12}
& \phA{82.19}{0.27}
& \phA{83.30}{1.43}
& \phA{81.82}{0.06}
& \phA{78.74}{0.46}
& \phA{83.54}{0.05}
& \phA{81.42}{0.12}
& \phBest{88.18}{0.02} \\

Rheumatoid arthritis and related disease
& \phA{80.85}{0.16}
& \phA{82.65}{0.24}
& \phA{80.62}{0.31}
& \phA{81.19}{1.31}
& \phA{79.60}{0.08}
& \phA{78.86}{0.22}
& \phA{80.74}{0.17}
& \phA{78.97}{0.25}
& \phBest{83.99}{0.29} \\

Sepsis and shock
& \phA{81.79}{0.05}
& \phA{84.17}{0.09}
& \phA{81.12}{0.24}
& \phA{82.36}{1.80}
& \phA{82.59}{0.10}
& \phA{83.04}{0.22}
& \phA{84.35}{0.10}
& \phA{82.59}{0.10}
& \phBest{88.76}{0.10} \\

Skin and soft tissue infection or ulcer
& \phA{80.52}{0.06}
& \phA{81.28}{0.14}
& \phA{79.75}{0.16}
& \phA{80.05}{0.70}
& \phA{79.63}{0.18}
& \phA{78.24}{0.19}
& \phA{81.40}{0.15}
& \phA{79.67}{0.14}
& \phBest{85.81}{0.14} \\

Structural heart disease
& \phA{85.23}{0.07}
& \phA{86.60}{0.09}
& \phA{84.20}{0.33}
& \phA{84.73}{1.32}
& \phA{82.92}{0.07}
& \phA{81.78}{0.30}
& \phA{84.36}{0.04}
& \phA{83.03}{0.12}
& \phBest{88.62}{0.06} \\

Substance and alcohol-related disorders
& \phA{82.00}{0.05}
& \phA{85.97}{0.03}
& \phA{82.39}{0.25}
& \phA{82.66}{1.94}
& \phA{82.51}{0.11}
& \phA{82.45}{0.29}
& \phA{82.61}{0.16}
& \phA{80.79}{0.11}
& \phBest{87.90}{0.05} \\

Thyroid disorders
& \phA{80.29}{0.08}
& \phBest{82.38}{0.05}
& \phA{80.32}{0.20}
& \phA{80.54}{1.00}
& \phA{76.58}{0.08}
& \phA{76.63}{0.19}
& \phA{77.27}{0.13}
& \phA{76.26}{0.09}
& \phA{81.43}{0.07} \\

Upper gastrointestinal disease
& \phA{85.09}{0.05}
& \phA{85.81}{0.06}
& \phA{84.43}{0.14}
& \phA{84.75}{0.59}
& \phA{81.80}{0.04}
& \phA{81.64}{0.18}
& \phA{83.21}{0.06}
& \phA{82.76}{0.08}
& \phBest{86.42}{0.10} \\

Urinary tract infections
& \phA{77.87}{0.05}
& \phA{79.82}{0.07}
& \phA{77.64}{0.17}
& \phA{78.01}{1.21}
& \phA{76.26}{0.05}
& \phA{75.92}{0.15}
& \phA{77.08}{0.21}
& \phA{75.30}{0.11}
& \phBest{82.02}{0.07} \\

\end{longtable}
\endgroup
\end{landscape}

\begin{landscape}
\begingroup
\fontsize{7}{8.6}\selectfont
\setlength{\tabcolsep}{2pt}
\renewcommand{\arraystretch}{1.10}
\setlength{\LTcapwidth}{\linewidth}

\newlength{\ivWidth}
\settowidth{\ivWidth}{\mbox{\bfseries\boldmath 88.88$\pm$8.88}}
\newcommand{\ivFit}[1]{\resizebox{\ivWidth}{!}{\shortstack{#1}}}
\newsavebox{\ivBox}

\def\ivCell#1#2/#3\ivStop{%
  \sbox{\ivBox}{%
    \ifx*#1\bfseries\boldmath #2\else#1#2\fi$\pm$#3}%
  \ifdim\wd\ivBox>\ivWidth
    \resizebox{\ivWidth}{!}{\usebox{\ivBox}}%
  \else
    \usebox{\ivBox}%
  \fi}

\def\ivCells#1 #2 #3 #4 #5 #6 #7 #8 #9\ivEnd{%
  & \ivCell#1\ivStop & \ivCell#2\ivStop & \ivCell#3\ivStop
  & \ivCell#4\ivStop & \ivCell#5\ivStop & \ivCell#6\ivStop
  & \ivCell#7\ivStop & \ivCell#8\ivStop & \ivCell#9\ivStop}

\newcommand{\ivRow}[2]{#1\ivCells#2\ivEnd\\}

\newcommand{\ivHeader}{%
Procedure or medication class
& \shortstack{Clinical\\Longformer}
& MedBERT
& MEME
& \ivFit{BioClinical\\ModernBERT}
& CLMBR
& MOTOR
& \ivFit{Context Clues\\GPT}
& \ivFit{Context Clues\\Mamba}
& DeepEHR \\}

\begin{longtable}{@{}
    >{\raggedright\arraybackslash}p{\dimexpr\linewidth-9\ivWidth-18\tabcolsep\relax}
    *{9}{>{\centering\arraybackslash}p{\ivWidth}}
    @{}}

\caption{Predictive performance of DeepEHR and eight EHR foundation models
across three procedure types and 86 medication classes.}
\label{tab:supp_interventions}\\

\toprule
\ivHeader
\midrule
\endfirsthead

\toprule
\ivHeader
\midrule
\endhead

\midrule
\endfoot

\bottomrule
\multicolumn{10}{@{}p{\linewidth}@{}}{%
Values are AUROC (\%), reported as the mean $\pm$ s.d. across five random seeds.
Bold values indicate the highest mean AUROC in each row.}\\
\endlastfoot


\multicolumn{10}{@{}l}{A. Procedure prediction} \\*
\midrule

\ivRow{Endotracheal intubation}
{66.59/0.83 71.09/0.23 65.92/1.54 68.59/1.38 65.24/0.59 65.20/0.33 69.05/1.62 61.98/1.34 *77.68/0.63}

\ivRow{Pleural drainage with device}
{64.15/0.53 71.28/0.48 63.30/9.50 55.07/10.13 59.41/2.14 60.85/3.24 67.23/3.78 61.31/2.10 *78.00/1.58}

\ivRow{Nasal enteral tube insertion}
{84.05/0.45 *84.70/0.15 83.37/1.54 78.41/4.35 77.35/0.61 72.03/0.93 83.45/0.76 81.95/1.11 79.77/3.16}


\midrule
\multicolumn{10}{@{}l}{B. Medication prediction} \\*
\midrule

\ivRow{A02A\enspace Antacids}
{66.43/0.93 69.08/0.68 65.82/1.28 66.29/0.54 67.54/0.89 62.62/0.53 70.93/0.78 68.21/0.86 *72.19/0.76}

\ivRow{A02B\enspace Drugs for peptic ulcer and gastro-oesophageal reflux disease (GORD)}
{58.74/0.41 60.46/0.18 58.99/0.23 59.34/0.19 59.39/0.27 58.23/0.15 61.96/0.13 60.30/0.32 *62.97/0.21}

\ivRow{A03A\enspace Drugs for functional gastrointestinal disorders}
{66.05/0.41 67.02/0.26 65.97/0.24 66.68/0.20 66.52/0.25 63.97/0.28 68.24/0.32 67.29/0.25 *70.51/0.25}

\ivRow{A03F\enspace Propulsives}
{62.24/0.71 63.94/0.18 60.78/1.12 62.49/0.23 60.97/0.45 59.90/0.29 63.32/0.19 61.11/0.37 *66.62/0.23}

\ivRow{A04A\enspace Antiemetics and antinauseants}
{57.39/0.32 59.28/0.42 57.60/0.45 58.04/0.27 58.15/0.53 57.12/0.28 59.96/0.36 57.85/0.36 *62.92/0.44}

\ivRow{A05A\enspace Bile therapy}
{85.71/0.91 87.53/0.60 83.60/1.05 87.73/0.98 84.67/2.37 80.63/3.93 *88.71/0.96 88.45/2.71 87.61/2.44}

\ivRow{A07A\enspace Intestinal antiinfectives}
{81.81/0.19 82.92/0.21 82.02/0.82 81.32/0.19 83.57/0.24 80.98/0.25 83.13/0.24 82.75/0.13 *84.47/0.44}

\ivRow{A07D\enspace Antipropulsives}
{80.48/3.21 84.13/0.75 80.04/1.76 79.98/0.44 80.15/0.70 74.74/0.70 85.03/0.46 81.81/1.17 *86.63/0.95}

\ivRow{A09A\enspace Digestives, including enzymes}
{86.01/0.38 *90.52/0.78 87.02/3.20 83.05/0.56 82.35/2.09 82.24/0.79 88.07/0.60 87.01/1.16 83.84/1.88}

\ivRow{A10B\enspace Blood glucose lowering drugs, excluding insulins}
{92.69/0.98 93.66/0.31 92.92/1.35 92.47/0.29 91.58/0.83 90.05/0.57 95.23/0.12 91.48/0.65 *95.32/0.25}

\ivRow{A11C\enspace Vitamin A and D, including combinations of the two}
{*81.90/0.84 80.81/0.93 78.12/1.63 76.85/0.73 78.58/1.07 80.09/0.73 80.98/0.59 77.89/1.20 80.36/0.89}

\ivRow{A11D\enspace Vitamin B1, plain and in combination with vitamin B6 and B12}
{64.91/0.70 72.33/0.55 68.15/1.42 68.18/0.18 71.92/0.12 69.00/0.21 72.87/0.22 68.75/0.13 *77.67/0.36}

\ivRow{A11G\enspace Ascorbic acid (vitamin C), including combinations}
{57.49/1.54 56.94/1.14 54.99/1.47 54.96/0.90 62.52/2.14 53.12/1.35 63.74/1.10 59.60/1.23 *64.50/1.28}

\ivRow{A11H\enspace Other plain vitamin preparations}
{87.28/0.94 88.22/1.11 86.62/1.40 85.80/0.60 83.63/0.89 84.71/0.58 *89.13/0.66 87.03/0.58 88.41/1.13}

\ivRow{A12A\enspace Calcium}
{63.67/0.33 67.53/0.31 63.16/0.37 66.57/0.23 64.58/0.54 61.07/1.15 66.18/0.40 64.37/0.85 *72.45/0.81}

\ivRow{A12C\enspace Other mineral supplements}
{61.25/0.68 64.79/0.56 61.81/0.72 62.83/0.30 66.92/0.57 60.70/0.67 *68.53/0.67 65.01/0.73 68.10/0.55}

\ivRow{B01A\enspace Antithrombotic agents}
{65.63/0.41 67.76/0.18 65.86/0.41 66.65/0.16 68.28/0.15 63.32/0.21 69.90/0.27 68.02/0.30 *71.28/0.13}

\ivRow{B02B\enspace Vitamin K and other hemostatics}
{70.22/1.21 74.13/0.36 71.12/0.92 71.38/0.19 84.48/0.20 72.52/0.27 84.30/0.19 81.39/0.54 *87.43/0.10}

\ivRow{B03A\enspace Iron preparations}
{61.21/2.28 62.65/0.91 58.93/1.56 60.44/0.38 67.38/0.79 59.10/0.90 70.20/0.71 68.83/0.80 *74.36/0.41}

\ivRow{B03B\enspace Vitamin B12 and folic acid}
{62.49/0.72 67.59/0.63 64.97/1.41 62.67/0.26 69.40/0.14 66.62/0.31 69.83/0.21 66.07/0.55 *73.44/0.27}

\ivRow{B05B\enspace Intravenous solutions}
{64.28/0.65 68.58/0.46 64.49/1.25 67.49/0.22 64.33/0.47 60.93/0.41 67.82/0.53 64.13/0.38 *74.04/0.47}

\ivRow{B05X\enspace Intravenous solution additives}
{61.98/0.87 65.34/0.18 63.23/0.67 64.46/0.17 68.27/0.18 60.95/0.18 68.75/0.11 66.68/0.18 *71.95/0.09}

\ivRow{C01A\enspace Cardiac glycosides}
{64.27/1.95 70.32/0.25 64.89/1.25 65.83/0.38 67.97/0.40 74.92/0.19 68.81/0.33 65.87/0.61 *77.39/0.58}

\ivRow{C01B\enspace Antiarrhythmics, class I and III}
{70.16/1.13 77.03/0.16 71.94/1.54 74.46/0.14 73.60/0.30 74.61/0.12 75.28/0.06 72.62/0.31 *81.09/0.33}

\ivRow{C01C\enspace Cardiac stimulants excluding cardiac glycosides}
{68.93/0.59 72.00/0.13 70.54/0.49 71.49/0.14 71.26/0.20 68.96/0.12 72.84/0.16 72.20/0.12 *76.53/0.24}

\ivRow{C01D\enspace Vasodilators used in cardiac diseases}
{72.93/1.10 77.22/0.49 74.00/2.16 75.75/0.41 75.74/0.43 71.86/0.40 78.34/0.26 75.52/0.25 *80.31/0.55}

\ivRow{C02A\enspace Antiadrenergic agents, centrally acting}
{63.56/1.02 69.99/0.78 65.40/1.37 66.29/0.30 65.50/0.44 70.27/0.41 68.87/0.47 65.85/0.94 *76.77/0.16}

\ivRow{C02C\enspace Antiadrenergic agents, peripherally acting}
{82.68/1.02 85.94/0.90 82.84/0.88 85.38/0.26 80.51/1.46 78.09/0.94 84.25/1.71 84.72/3.55 *90.67/2.18}

\ivRow{C02D\enspace Agents acting on arteriolar smooth muscle}
{64.50/1.27 68.32/0.30 64.38/1.42 66.33/0.37 66.88/0.27 68.62/0.13 69.64/0.32 66.73/0.25 *78.02/0.22}

\ivRow{C03A\enspace Low-ceiling diuretics, thiazides}
{62.17/1.25 70.54/0.77 62.99/1.45 65.06/1.28 73.14/0.66 71.96/0.28 72.75/0.34 68.93/0.82 *78.79/0.37}

\ivRow{C03C\enspace High-ceiling diuretics}
{65.43/0.81 70.28/0.20 68.21/0.84 69.27/0.19 71.15/0.06 68.19/0.18 73.39/0.24 70.92/0.14 *78.07/0.19}

\ivRow{C03D\enspace Aldosterone antagonists and other potassium-sparing agents}
{58.04/1.26 63.72/0.35 61.31/1.99 59.84/0.62 66.99/0.88 63.19/0.83 68.71/0.43 64.15/0.68 *74.33/0.62}

\ivRow{C07A\enspace Beta blocking agents}
{63.79/0.54 66.42/0.22 63.74/0.57 65.33/0.15 66.37/0.15 65.97/0.06 67.63/0.07 65.66/0.24 *72.81/0.18}

\ivRow{C08C\enspace Selective calcium channel blockers with mainly vascular effects}
{64.62/1.70 68.45/0.40 64.37/1.66 65.83/0.16 68.65/0.36 70.31/0.13 70.59/0.25 67.40/0.41 *80.52/0.19}

\ivRow{C08D\enspace Selective calcium channel blockers with direct cardiac effects}
{63.46/1.59 69.20/0.47 62.37/1.45 64.90/0.35 66.20/0.34 74.23/0.27 63.64/0.46 61.24/0.31 *77.23/0.36}

\ivRow{C09A\enspace ACE inhibitors, plain}
{62.86/0.86 66.77/0.40 63.29/1.05 64.29/0.25 69.48/0.34 66.99/0.49 70.62/0.19 68.06/0.38 *76.16/0.13}

\ivRow{C09C\enspace Angiotensin II receptor blockers (ARBs), plain}
{82.68/1.06 84.56/0.43 81.69/1.90 82.58/0.39 82.92/0.35 80.94/0.44 84.92/0.53 81.90/0.62 *86.81/0.51}

\ivRow{C10A\enspace Lipid modifying agents, plain}
{68.10/0.92 70.41/0.33 67.56/0.64 69.14/0.15 71.36/0.29 68.85/0.30 72.72/0.15 69.21/0.51 *73.97/0.33}

\ivRow{D06A\enspace Antibiotics for topical use}
{85.32/1.02 88.90/0.20 86.59/0.78 88.39/0.28 90.00/0.34 84.79/0.25 91.16/0.14 90.02/0.51 *93.45/0.16}

\ivRow{D08A\enspace Antiseptics and disinfectants}
{72.20/0.41 73.86/0.16 71.96/0.42 72.60/0.09 72.66/0.29 70.07/0.23 74.07/0.17 72.63/0.09 *76.49/0.20}

\ivRow{G04B\enspace Urologicals}
{81.69/0.26 *85.65/1.12 82.19/3.72 81.47/0.92 78.87/1.22 76.12/2.20 81.18/1.25 80.68/1.65 83.52/2.41}

\ivRow{G04C\enspace Drugs used in benign prostatic hypertrophy}
{62.78/0.56 *73.78/0.85 69.68/3.46 65.00/0.60 65.39/0.90 65.46/0.64 65.62/0.63 62.35/0.62 67.75/0.96}

\ivRow{H01B\enspace Posterior pituitary lobe hormones}
{88.93/0.50 90.80/0.13 89.83/0.61 90.64/0.06 90.94/0.22 86.39/0.14 92.33/0.08 91.12/0.17 *92.92/0.18}

\ivRow{H01C\enspace Hypothalamic hormones}
{88.08/1.40 92.38/0.39 89.23/1.80 87.10/0.59 95.66/0.23 89.45/0.47 96.01/0.31 94.62/0.29 *97.12/0.28}

\ivRow{H02A\enspace Corticosteroids for systemic use, plain}
{63.40/0.87 66.61/0.21 63.83/0.76 64.48/0.34 69.41/0.10 62.20/0.23 71.63/0.34 68.60/0.47 *74.90/0.38}

\ivRow{H03A\enspace Thyroid preparations}
{59.86/0.42 *67.05/0.29 63.81/1.00 61.08/0.47 62.03/0.49 62.30/0.75 62.81/0.33 60.19/0.88 66.19/0.72}

\ivRow{H04A\enspace Glycogenolytic hormones}
{62.07/0.23 65.06/0.40 61.63/0.73 64.39/0.29 63.85/0.47 59.37/0.23 66.26/0.32 63.22/0.56 *69.72/0.50}

\ivRow{H05B\enspace Anti-parathyroid agents}
{80.78/1.43 95.50/1.08 91.70/1.12 86.81/1.67 95.23/2.76 86.86/2.46 96.50/0.59 87.79/1.59 *98.78/0.32}

\ivRow{J01A\enspace Tetracyclines}
{84.11/2.18 *86.34/0.66 83.41/0.94 84.54/0.53 83.79/0.92 78.51/0.37 86.30/0.47 83.62/0.93 86.08/0.42}

\ivRow{J01C\enspace Beta-lactam antibacterials, penicillins}
{66.92/1.38 70.52/0.21 67.91/1.04 68.55/0.46 69.08/0.25 66.37/0.11 70.80/0.15 69.04/0.40 *73.11/0.30}

\ivRow{J01D\enspace Other beta-lactam antibacterials}
{75.10/0.53 77.09/0.20 75.60/0.40 75.76/0.11 75.82/0.15 72.48/0.13 77.63/0.11 76.15/0.21 *79.03/0.04}

\ivRow{J01E\enspace Sulfonamides and trimethoprim}
{79.88/1.33 82.06/0.59 81.63/1.45 80.46/0.48 81.24/0.79 77.57/0.53 82.08/0.60 80.30/1.11 *84.28/0.72}

\ivRow{J01F\enspace Macrolides, lincosamides and streptogramins}
{83.69/0.39 85.63/0.27 83.44/0.77 83.22/0.17 84.22/0.28 80.75/0.37 85.98/0.19 84.62/0.39 *87.78/0.36}

\ivRow{J01G\enspace Aminoglycoside antibacterials}
{79.99/1.44 *93.83/1.36 88.11/4.77 89.01/1.02 67.03/3.78 75.48/3.35 81.24/3.09 80.89/3.35 79.66/7.10}

\ivRow{J01M\enspace Quinolone antibacterials}
{75.78/0.63 77.22/0.30 74.90/0.82 75.82/0.15 75.36/0.24 72.04/0.33 77.39/0.15 75.83/0.37 *78.32/0.38}

\ivRow{J01X\enspace Other antibacterials}
{75.11/0.59 76.77/0.14 74.93/0.59 76.05/0.10 76.89/0.08 73.62/0.11 78.70/0.06 77.45/0.09 *79.45/0.08}

\ivRow{J02A\enspace Antimycotics for systemic use}
{85.68/0.85 89.41/0.36 86.85/1.04 85.73/0.34 87.33/0.66 84.13/0.66 89.67/0.42 87.68/0.47 *90.06/0.15}

\ivRow{L03A\enspace Immunostimulants}
{89.45/3.32 92.84/0.68 89.55/0.84 92.45/0.31 93.54/0.94 86.99/1.29 96.98/1.34 93.17/1.55 *98.46/0.50}

\ivRow{L04A\enspace Immunosuppressants}
{75.36/1.85 83.80/0.37 79.39/1.39 78.24/0.30 84.85/0.30 84.21/0.25 85.61/0.46 83.46/0.73 *90.64/0.20}

\ivRow{M01A\enspace Antiinflammatory and antirheumatic products, non-steroids}
{56.96/1.19 63.24/0.47 59.39/0.41 58.68/0.76 70.73/0.39 68.89/0.17 70.74/0.48 67.16/0.44 *72.36/0.31}

\ivRow{M02A\enspace Topical products for joint and muscular pain}
{90.92/7.90 98.30/0.84 92.77/8.63 *99.39/0.41 72.51/19.97 51.07/21.86 91.55/4.47 85.86/8.07 75.07/17.51}

\ivRow{M03A\enspace Muscle relaxants, peripherally acting agents}
{65.69/1.06 72.08/0.39 67.29/1.89 68.93/0.43 71.23/0.20 67.97/0.34 74.57/0.70 70.46/0.45 *80.36/0.38}

\ivRow{M03B\enspace Muscle relaxants, centrally acting agents}
{82.32/0.62 84.36/0.37 82.36/1.28 84.49/0.32 80.05/0.53 79.70/1.31 82.60/0.85 80.77/0.58 *85.87/0.25}

\ivRow{M04A\enspace Antigout preparations}
{67.79/0.25 68.95/0.29 68.10/1.09 67.42/0.64 68.02/0.72 65.75/1.09 71.72/0.59 69.86/0.90 *72.30/0.73}

\ivRow{N01A\enspace Anesthetics, general}
{65.53/0.66 70.01/0.17 67.36/0.80 69.16/0.02 67.91/0.25 64.47/0.16 70.36/0.11 68.95/0.17 *73.30/0.16}

\ivRow{N01B\enspace Anesthetics, local}
{73.95/0.51 76.54/0.20 74.44/0.65 74.99/0.14 73.40/0.16 72.01/0.24 76.03/0.14 74.34/0.13 *77.91/0.17}

\ivRow{N03A\enspace Antiepileptics}
{70.91/0.99 76.59/0.18 73.46/1.60 75.09/0.19 73.78/0.32 74.52/0.33 75.34/0.21 72.54/0.21 *80.12/0.19}

\ivRow{N04A\enspace Anticholinergic agents}
{90.39/2.08 95.19/0.72 90.55/2.41 *95.94/0.94 88.32/7.98 93.17/2.76 94.25/6.80 89.63/3.60 92.11/7.00}

\ivRow{N04B\enspace Dopaminergic agents}
{78.65/1.72 83.36/1.27 77.88/1.40 85.41/1.36 77.14/4.51 82.07/0.70 82.05/0.84 85.23/1.51 *85.60/2.19}

\ivRow{N05A\enspace Antipsychotics}
{65.25/0.35 67.48/0.18 65.84/0.59 66.84/0.10 65.50/0.35 64.79/0.29 66.58/0.18 65.49/0.29 *72.55/0.33}

\ivRow{N05B\enspace Anxiolytics}
{60.21/0.22 62.62/0.17 61.03/0.74 61.78/0.06 61.38/0.30 62.09/0.23 62.67/0.20 61.51/0.09 *65.34/0.27}

\ivRow{N05C\enspace Hypnotics and sedatives}
{65.13/0.73 69.86/0.19 67.16/0.70 68.32/0.07 66.65/0.15 64.31/0.24 68.41/0.19 67.44/0.26 *71.63/0.23}

\ivRow{N06A\enspace Antidepressants}
{67.31/0.50 69.27/0.27 67.30/0.26 67.02/0.29 66.67/0.36 65.94/0.19 69.03/0.23 67.66/0.40 *71.24/0.32}

\ivRow{N06B\enspace Psychostimulants, agents used for ADHD and nootropics}
{75.49/1.16 *77.62/2.88 67.28/2.49 73.35/3.87 74.87/7.39 67.66/6.33 69.37/2.02 70.89/6.39 75.59/13.39}

\ivRow{N06D\enspace Anti-dementia drugs}
{82.21/1.52 85.78/2.11 79.77/2.40 86.64/0.59 85.82/2.29 88.26/1.03 83.31/2.16 82.53/1.94 *91.69/1.71}

\ivRow{N07B\enspace Drugs used in addictive disorders}
{82.74/0.64 *87.79/0.20 84.48/0.74 83.97/0.22 85.63/0.40 84.16/0.29 86.67/0.32 84.54/0.59 86.86/0.50}

\ivRow{P01A\enspace Agents against amoebiasis and other protozoal diseases}
{85.38/1.86 88.36/0.50 85.28/3.04 82.71/1.59 89.57/0.68 84.34/1.21 90.46/0.72 87.34/1.04 *92.82/0.79}

\ivRow{P01B\enspace Antimalarials}
{*91.17/0.18 84.31/1.32 86.14/0.72 84.16/0.74 88.03/1.32 87.17/0.82 89.14/0.58 85.67/1.46 87.56/0.73}

\ivRow{R03D\enspace Other systemic drugs for obstructive airway diseases}
{75.19/1.16 75.60/2.01 70.31/2.73 74.91/0.77 75.27/1.46 73.51/1.76 80.55/1.54 *82.22/1.42 81.49/3.41}

\ivRow{R05C\enspace Expectorants, excluding combinations with cough suppressants}
{82.00/0.77 84.39/0.12 83.16/0.97 82.85/0.20 82.48/0.23 77.67/0.14 84.95/0.25 83.51/0.30 *85.74/0.57}

\ivRow{R05D\enspace Cough suppressants, excluding combinations with expectorants}
{83.60/1.41 *88.08/0.63 82.62/3.99 80.10/0.93 81.26/0.63 81.07/0.94 85.97/0.89 84.25/0.44 87.89/0.64}

\ivRow{R06A\enspace Antihistamines for systemic use}
{58.23/0.75 60.12/0.27 57.09/0.48 57.92/0.44 58.86/0.90 59.63/0.20 61.23/0.42 58.76/0.50 *63.07/0.21}

\ivRow{S01E\enspace Antiglaucoma preparations and miotics}
{80.88/1.18 *86.20/0.86 81.71/2.00 80.85/0.30 81.14/1.27 85.60/0.75 84.81/0.76 82.91/0.84 85.50/0.56}

\ivRow{V03A\enspace All other therapeutic products}
{63.30/1.47 66.96/0.39 63.06/2.47 60.63/0.29 69.26/0.69 62.17/0.39 71.42/0.66 67.54/0.40 *76.43/0.37}

\ivRow{V08A\enspace X-ray contrast media, iodinated}
{86.39/0.32 87.63/0.62 87.03/1.30 85.73/1.23 83.44/0.64 84.58/0.42 86.69/0.62 85.19/0.38 *89.19/0.40}

\ivRow{V08B\enspace X-ray contrast media, non-iodinated}
{84.45/0.92 86.48/0.22 84.28/0.58 85.30/0.12 82.55/1.02 82.23/0.51 86.12/0.24 83.09/0.59 *88.08/0.56}

\end{longtable}
\endgroup
\end{landscape}

\begin{landscape}
\begin{table*}[p]
\centering
\caption{Predictive performance of DeepEHR and eight EHR foundation models
across quintiles of physiological change.}
\label{tab:supp_event_variability}

\small
\setlength{\tabcolsep}{6pt}
\renewcommand{\arraystretch}{1.00}

\resizebox{\linewidth}{!}{%
\begin{tabular}{@{}ll*{9}{c}@{}}
\toprule
Task & Quintile
& ClinicalLongformer
& MedBERT
& MEME
& \shortstack{BioClinical\\ModernBERT}
& CLMBR
& MOTOR
& \shortstack{Context\\Clues--GPT}
& \shortstack{Context\\Clues--Mamba}
& DeepEHR \\
\midrule

Mortality ($n=26$) & Q1
& $67.58\pm4.85$ & $72.91\pm6.96$ & $70.26\pm8.28$
& $68.68\pm8.63$ & $76.61\pm5.53$ & $69.10\pm4.91$
& $79.58\pm2.80$ & $78.59\pm3.57$
& {\boldmath$88.16\pm1.85$} \\

& Q2
& $70.53\pm5.59$ & $72.28\pm8.42$ & $69.58\pm8.73$
& $67.94\pm8.47$ & $79.34\pm7.66$ & $71.37\pm7.74$
& $81.90\pm3.71$ & $79.68\pm3.96$
& {\boldmath$88.89\pm2.63$} \\

& Q3
& $72.61\pm6.42$ & $74.33\pm7.92$ & $71.05\pm6.41$
& $69.35\pm7.37$ & $80.09\pm6.98$ & $72.21\pm8.30$
& $82.28\pm4.18$ & $80.59\pm4.45$
& {\boldmath$88.88\pm2.70$} \\

& Q4
& $69.02\pm5.75$ & $73.11\pm7.62$ & $68.94\pm7.11$
& $67.18\pm8.45$ & $75.94\pm6.46$ & $70.71\pm6.58$
& $78.79\pm4.24$ & $77.43\pm4.54$
& {\boldmath$86.81\pm2.57$} \\

& Q5
& $66.68\pm5.18$ & $72.14\pm7.02$ & $70.90\pm6.25$
& $67.03\pm7.58$ & $76.95\pm4.98$ & $71.17\pm4.61$
& $77.49\pm4.30$ & $76.75\pm4.14$
& {\boldmath$85.59\pm3.03$} \\

\midrule

Length of stay ($n=19$) & Q1
& $0.221\pm0.076$ & $0.347\pm0.093$ & $0.261\pm0.089$
& $0.298\pm0.120$ & $0.308\pm0.069$ & $0.214\pm0.056$
& $0.339\pm0.043$ & $0.322\pm0.054$
& {\boldmath$0.483\pm0.070$} \\

& Q2
& $0.242\pm0.092$ & $0.378\pm0.120$ & $0.289\pm0.098$
& $0.329\pm0.121$ & $0.346\pm0.082$ & $0.251\pm0.083$
& $0.406\pm0.089$ & $0.359\pm0.072$
& {\boldmath$0.509\pm0.088$} \\

& Q3
& $0.215\pm0.049$ & $0.367\pm0.087$ & $0.258\pm0.094$
& $0.304\pm0.101$ & $0.331\pm0.067$ & $0.236\pm0.058$
& $0.394\pm0.067$ & $0.343\pm0.048$
& {\boldmath$0.497\pm0.086$} \\

& Q4
& $0.241\pm0.065$ & $0.366\pm0.095$ & $0.266\pm0.096$
& $0.298\pm0.101$ & $0.343\pm0.079$ & $0.253\pm0.099$
& $0.419\pm0.088$ & $0.376\pm0.072$
& {\boldmath$0.517\pm0.094$} \\

& Q5
& $0.201\pm0.051$ & $0.346\pm0.083$ & $0.269\pm0.076$
& $0.293\pm0.103$ & $0.329\pm0.085$ & $0.228\pm0.068$
& $0.395\pm0.090$ & $0.348\pm0.077$
& {\boldmath$0.493\pm0.098$} \\

\midrule

ICU readmission ($n=8$) & Q1
& $61.20\pm3.31$ & $64.41\pm2.87$ & $62.89\pm3.17$
& $61.92\pm3.22$ & $62.61\pm2.78$ & $60.48\pm3.08$
& $64.60\pm2.70$ & $62.77\pm2.88$
& {\boldmath$66.29\pm3.00$} \\

& Q2
& $61.79\pm2.81$ & $65.09\pm2.08$ & $63.11\pm2.11$
& $62.77\pm2.19$ & $62.99\pm1.81$ & $60.41\pm1.75$
& $65.76\pm2.20$ & $63.70\pm2.61$
& {\boldmath$67.03\pm1.54$} \\

& Q3
& $61.26\pm2.58$ & $63.88\pm1.50$ & $61.97\pm2.00$
& $62.01\pm2.22$ & $63.08\pm2.01$ & $59.79\pm1.82$
& $65.56\pm2.09$ & $62.34\pm1.91$
& {\boldmath$67.23\pm1.65$} \\

& Q4
& $60.31\pm1.73$ & $63.63\pm1.91$ & $61.05\pm2.28$
& $61.62\pm2.29$ & $61.97\pm1.61$ & $59.23\pm1.75$
& $64.33\pm1.88$ & $61.46\pm2.05$
& {\boldmath$66.74\pm1.84$} \\

& Q5
& $59.39\pm2.27$ & $61.91\pm1.72$ & $59.92\pm1.88$
& $60.35\pm2.43$ & $60.89\pm1.56$ & $58.16\pm2.19$
& $63.43\pm1.73$ & $60.78\pm1.37$
& {\boldmath$65.11\pm1.49$} \\

\midrule

Disease phenotyping ($n=23$) & Q1
& $74.69\pm7.87$ & $78.91\pm6.15$ & $75.43\pm6.63$
& $76.05\pm5.95$ & $77.85\pm6.21$ & $75.04\pm5.38$
& $79.13\pm5.81$ & $76.42\pm7.13$
& {\boldmath$82.99\pm5.03$} \\

& Q2
& $76.82\pm5.32$ & $79.72\pm4.72$ & $76.53\pm5.89$
& $76.92\pm5.37$ & $78.72\pm4.81$ & $76.76\pm3.93$
& $79.84\pm4.83$ & $77.64\pm5.29$
& {\boldmath$83.70\pm3.69$} \\

& Q3
& $77.28\pm4.68$ & $79.92\pm3.94$ & $76.40\pm5.88$
& $77.04\pm4.32$ & $78.63\pm4.35$ & $75.83\pm4.36$
& $80.26\pm3.89$ & $78.22\pm4.61$
& {\boldmath$84.30\pm3.57$} \\

& Q4
& $76.29\pm4.31$ & $79.43\pm3.45$ & $76.00\pm4.39$
& $76.21\pm5.28$ & $78.00\pm4.55$ & $75.07\pm4.34$
& $79.89\pm3.99$ & $77.12\pm4.59$
& {\boldmath$83.26\pm3.44$} \\

& Q5
& $76.55\pm3.62$ & $79.20\pm3.38$ & $76.59\pm3.37$
& $76.30\pm4.17$ & $77.96\pm3.84$ & $74.89\pm3.54$
& $79.56\pm3.48$ & $76.72\pm4.30$
& {\boldmath$82.76\pm3.32$} \\

\midrule

Procedure prediction ($n=13$) & Q1
& $67.11\pm11.59$ & $69.27\pm12.82$ & $66.76\pm9.52$
& $62.21\pm12.20$ & $60.32\pm10.30$ & $61.58\pm10.83$
& $67.94\pm9.70$ & $64.11\pm8.92$
& {\boldmath$78.37\pm6.71$} \\

& Q2
& $57.77\pm17.71$ & $62.63\pm16.05$ & $58.41\pm16.70$
& $56.71\pm13.35$ & $63.58\pm8.57$ & $57.80\pm11.98$
& $69.32\pm8.07$ & $64.37\pm7.70$
& {\boldmath$77.62\pm4.55$} \\

& Q3
& $58.07\pm13.55$ & $62.35\pm12.79$ & $58.72\pm15.56$
& $58.24\pm13.39$ & $59.68\pm7.28$ & $53.71\pm13.93$
& $65.34\pm9.88$ & $61.51\pm10.21$
& {\boldmath$79.43\pm6.91$} \\

& Q4
& $61.25\pm13.67$ & $63.37\pm16.60$ & $62.81\pm13.51$
& $63.75\pm10.99$ & $63.00\pm6.24$ & $48.59\pm15.20$
& $62.18\pm11.96$ & $60.49\pm6.03$
& {\boldmath$71.61\pm8.43$} \\

& Q5
& $64.65\pm13.07$ & $64.21\pm18.85$ & $60.32\pm17.66$
& $61.33\pm12.37$ & $63.77\pm8.24$ & $54.48\pm23.01$
& $62.81\pm15.23$ & $51.37\pm21.86$
& {\boldmath$74.30\pm10.23$} \\

\midrule

Medication prediction ($n=8$) & Q1
& $70.48\pm2.38$ & $73.76\pm1.93$ & $71.27\pm1.89$
& $71.38\pm2.19$ & $73.05\pm1.94$ & $70.71\pm1.83$
& $74.86\pm2.09$ & $72.48\pm2.06$
& {\boldmath$78.37\pm1.51$} \\

& Q2
& $69.80\pm2.59$ & $73.73\pm2.03$ & $70.61\pm2.39$
& $71.44\pm2.09$ & $72.34\pm2.54$ & $70.06\pm2.39$
& $74.57\pm2.12$ & $71.99\pm2.74$
& {\boldmath$78.00\pm1.65$} \\

& Q3
& $69.76\pm2.08$ & $73.44\pm1.22$ & $70.32\pm1.97$
& $70.54\pm1.67$ & $72.07\pm2.12$ & $69.96\pm1.95$
& $73.80\pm2.20$ & $71.52\pm2.15$
& {\boldmath$77.47\pm1.59$} \\

& Q4
& $68.64\pm2.37$ & $73.00\pm1.76$ & $69.92\pm1.82$
& $69.93\pm2.05$ & $71.51\pm1.71$ & $69.51\pm1.99$
& $73.88\pm1.79$ & $71.51\pm1.71$
& {\boldmath$77.37\pm1.44$} \\

& Q5
& $67.56\pm2.15$ & $72.16\pm1.39$ & $68.67\pm2.14$
& $69.18\pm1.94$ & $70.62\pm2.27$ & $68.68\pm1.79$
& $72.93\pm1.83$ & $70.43\pm1.89$
& {\boldmath$76.36\pm1.52$} \\

\bottomrule
\end{tabular}%
}

\par\smallskip

\end{table*}
\end{landscape}


\begin{figure}[htbp]
    \centering
    \includegraphics[width=\textwidth]{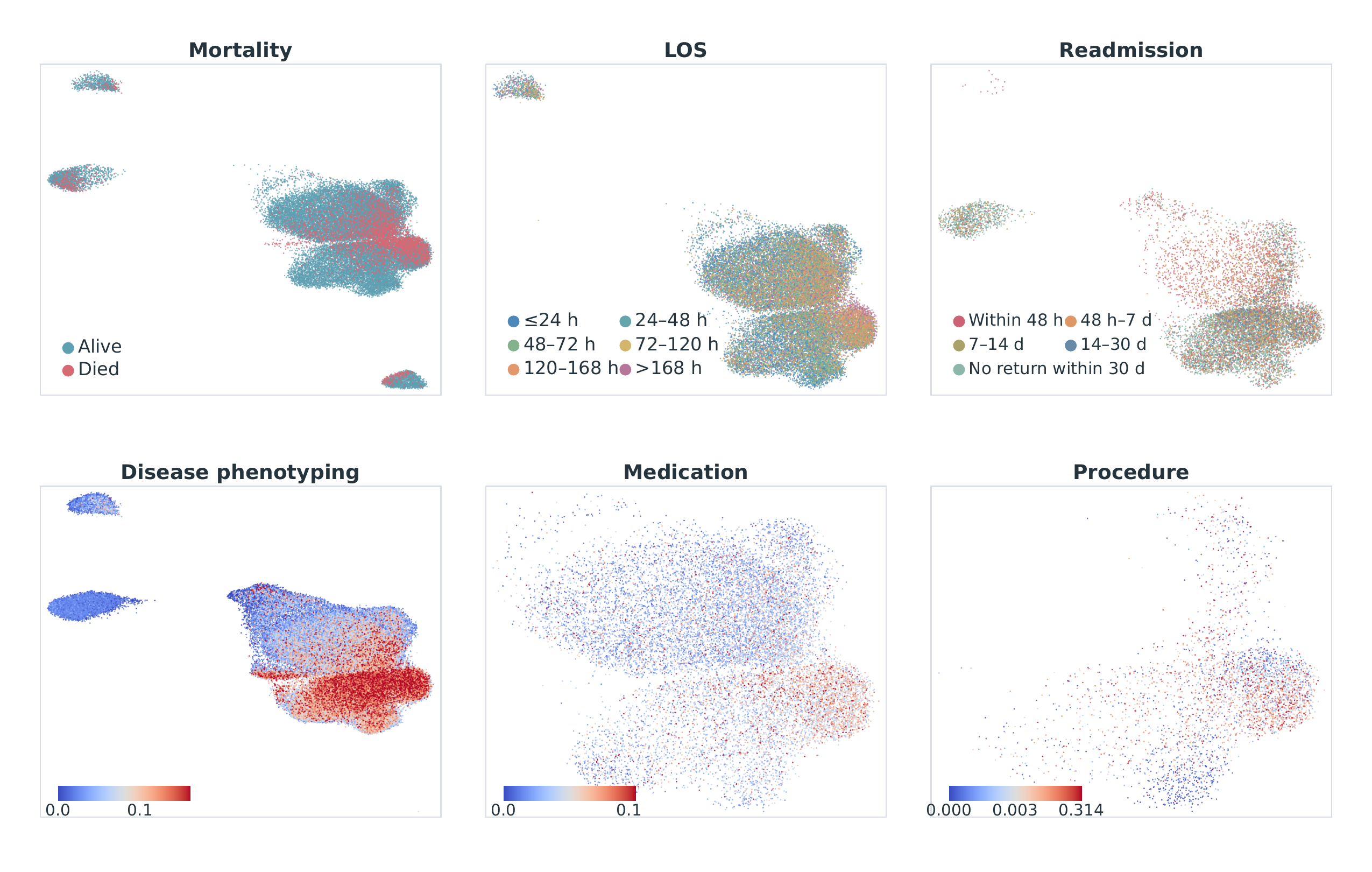}
    \caption{
    Visualisation of DeepEHR representations.
    Each point represents an ICU stay, with all six panels sharing
    the same two-dimensional UMAP projection.
    In the top row, colours indicate the ground-truth classes for
    in-hospital mortality, remaining ICU length of stay (LOS) and
    ICU readmission, from left to right.
    In the bottom row, colours indicate the mean Brier score across
    known labels for each ICU stay for disease phenotyping,
    medication prediction and procedure prediction, from left to
    right. Blue and red indicate lower and higher prediction errors,
    respectively, with a separate colour scale for each task.
    }
    \label{fig:representation}
\end{figure}

\begin{figure}[htbp]
    \centering
    \includegraphics[width=0.65\textwidth]
    {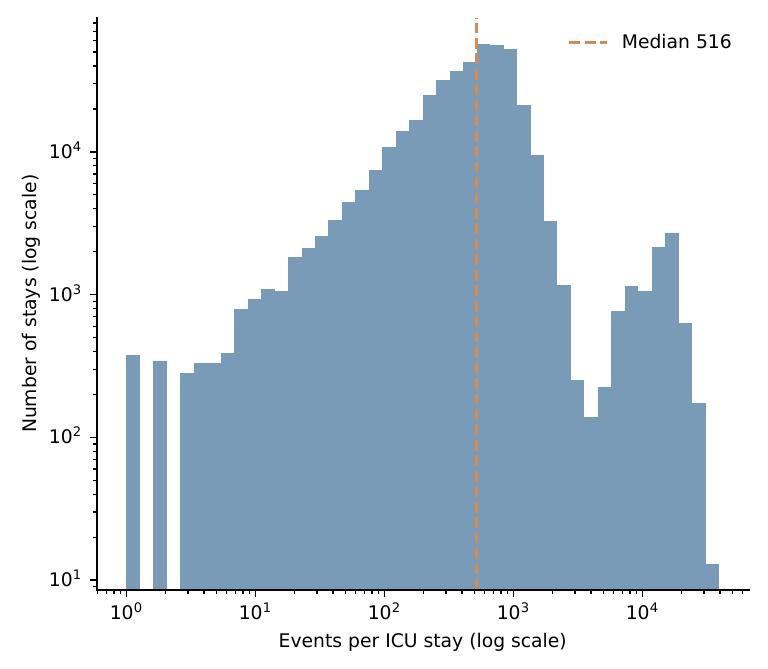}
    \caption{
    Distribution of clinical event counts in HarmoICU.
    The histogram shows the number of clinical events
    recorded per ICU stay during the first 48 hours
    after ICU admission. Both axes are logarithmically
    scaled. The vertical dashed line indicates the
    median of 516 events per ICU stay.
    }
    \label{fig:supp_event_density}
\end{figure}

\begin{figure}[htbp]
    \centering
    \includegraphics[width=\textwidth]
    {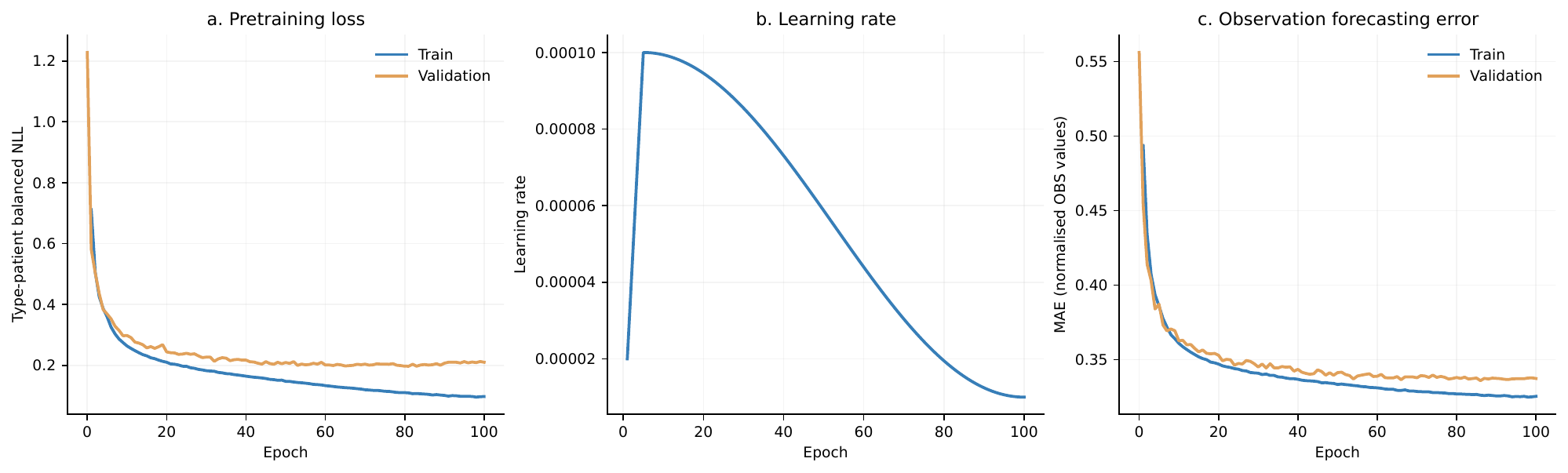}
    \caption{
    Self-supervised pretraining dynamics of DeepEHR.
    a, Training and validation censored negative log-likelihood
    (NLL) across 100 pretraining epochs, balanced across
    observation types and ICU stays.
    b, Learning rate schedule with a five-epoch linear warm-up
    followed by cosine annealing.
    c, Training and validation mean absolute error (MAE)
    for clinical observation forecasting in the normalised
    value space.
    }
    \label{fig:pretraining_dynamics}
\end{figure}

\begin{figure}[htbp]
    \centering
    \includegraphics[width=\textwidth]
    {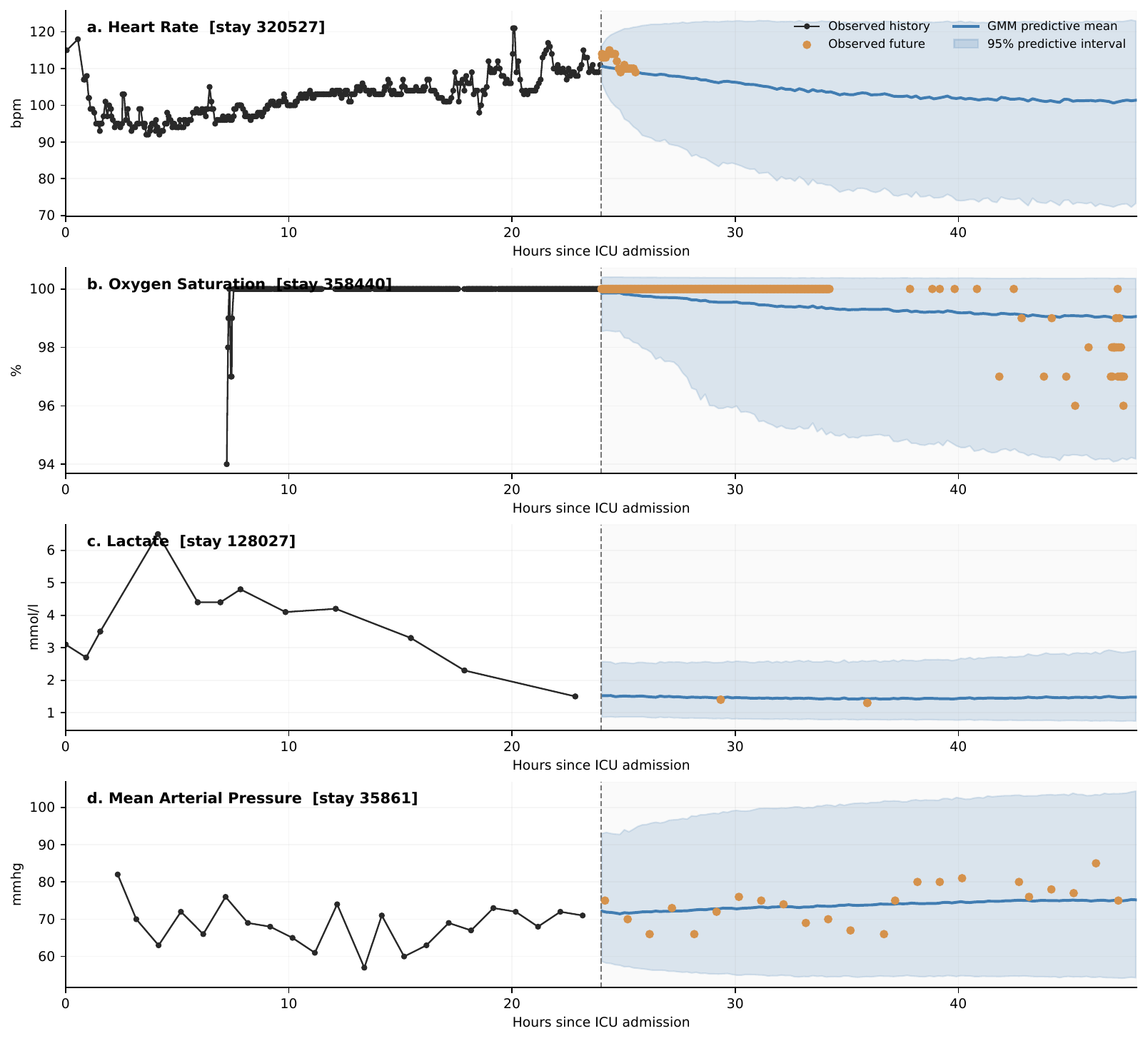}
    \caption{
    Probabilistic forecasting by DeepEHR.
    a--d, Representative forecasts of heart rate, oxygen
    saturation, lactate and mean arterial pressure,
    respectively, from four different ICU stays.
    DeepEHR uses clinical events recorded during the first
    24 hours after ICU admission to predict observation
    values over the subsequent 24 hours.
    Black lines and markers indicate historical observations,
    orange markers indicate future observations, and blue
    lines and shaded regions represent predictive means
    and 95\% predictive intervals, respectively.
    Vertical dashed lines indicate the forecasting cutoff.
    }
    \label{fig:supp_probabilistic_forecasting}
\end{figure}

\begin{figure}[htbp]
    \centering
    \includegraphics[width=\textwidth]
    {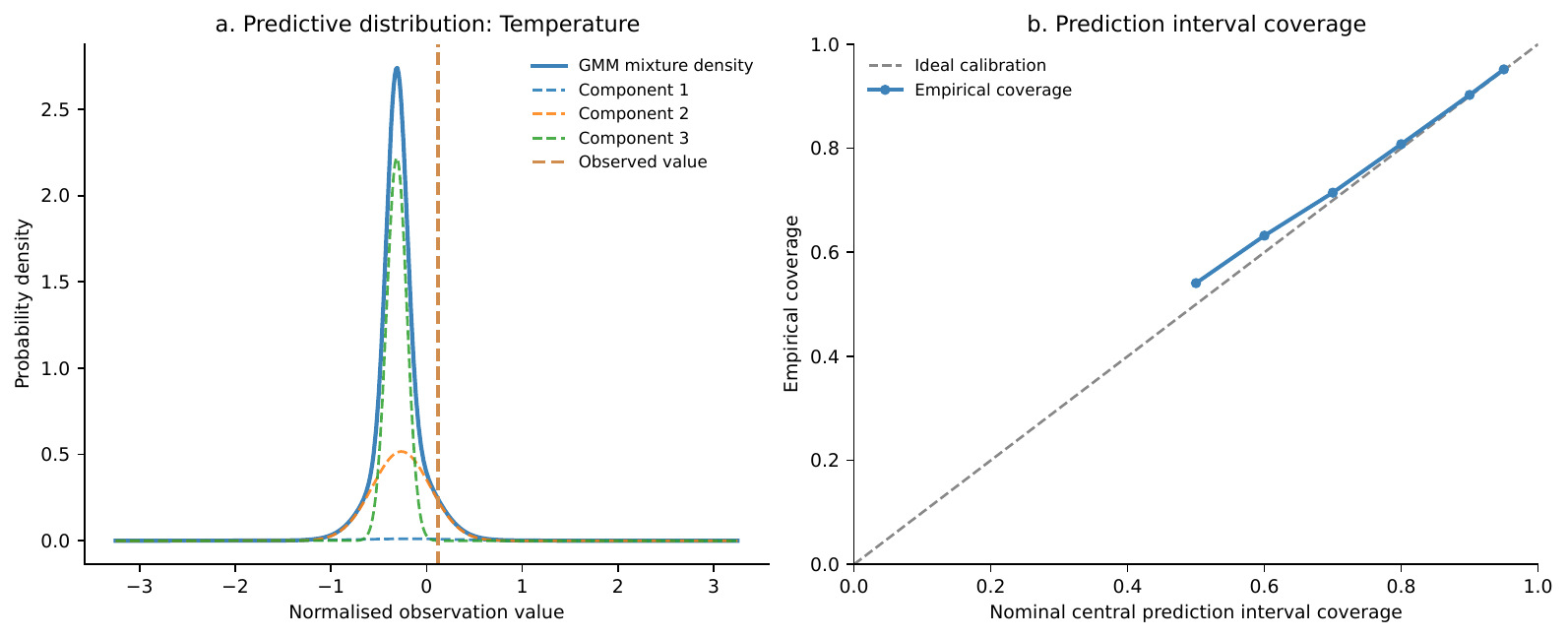}
    \caption{
    Predictive uncertainty and calibration of DeepEHR.
    a, Representative predictive distribution of normalised
    body temperature generated by the Gaussian mixture model
    (GMM). The solid blue line represents the mixture density,
    coloured dashed curves indicate the three weighted Gaussian
    components, and the vertical dashed line marks the observed
    value.
    b, Empirical coverage of central prediction intervals
    against nominal coverage levels ranging from 50\% to 95\%.
    The dashed diagonal indicates perfect calibration.
    }
    \label{fig:supp_gmm_calibration}
\end{figure}

\begin{table}[htbp]
    \caption{Characteristics of HarmoICU.}
    \label{tab:harmoicu}
    \centering
    \small
    \setlength{\tabcolsep}{4pt}
    \begin{tabular}{@{}lrrrrrr@{}}
        \toprule
        & & \multicolumn{4}{c}{Event types} & \\
        \cmidrule(lr){3-6}
        Database &
        \shortstack{ICU\\stays} &
        Observation &
        Medication &
        Procedure &
        \shortstack{Continuous\\treatment} &
        \shortstack{Clinical\\events} \\
        \midrule
        MIMIC-III & 50,122  & 107 & 62 & 10 & 6 & 30,535,710 \\
        MIMIC-IV  & 94,434  & 103 & 66 & 11 & 6 & 52,437,048 \\
        eICU      & 195,547 & 66  & 5  & 0  & 0 & 129,371,122 \\
        HiRID     & 9,153   & 32  & 48 & 0  & 0 & 119,080,322 \\
        SICdb     & 27,121  & 54  & 0  & 0  & 0 & 6,445,613 \\
        EHRSHOT   & 1,870   & 52  & 0  & 0  & 0 & 721,648 \\
        INSPIRE   & 14,179  & 47  & 0  & 0  & 0 & 6,102,257 \\
        NWICU     & 28,404  & 70  & 0  & 8  & 0 & 4,011,907 \\
        \midrule
        \textbf{HarmoICU}
        & \textbf{420,830}
        & \textbf{107}
        & \textbf{97}
        & \textbf{16}
        & \textbf{6}
        & \textbf{348,705,627} \\
        \bottomrule
    \end{tabular}

    \vspace{3pt}
    \begin{minipage}{\linewidth}
        \footnotesize
        Event type counts for HarmoICU represent the number
        of distinct event types observed across all eight
        databases after harmonisation.
    \end{minipage}
\end{table}

\begin{table}[htbp]
    \centering
    \caption{Eligible ICU stays and labels across 134 clinical tasks.}
    \label{tab:task_cohorts}
    \small
    \setlength{\tabcolsep}{4pt}
    \renewcommand{\arraystretch}{1.15}

    \resizebox{\textwidth}{!}{%
    \begin{tabular}{@{}llrrrrrr@{}}
        \toprule
        & & & \multicolumn{3}{c}{Eligible ICU stays}
        & \multicolumn{2}{c}{Labels} \\
        \cmidrule(lr){4-6}
        \cmidrule(lr){7-8}
        Task setting & Classification & Tasks
        & Training & Test & Total
        & Observed & Positive \\
        \midrule
        In-hospital mortality
        & Binary & 1
        & 149,341 & 37,029 & 186,370
        & 186,370 & 23,622 \\

        Remaining ICU length of stay
        & Multiclass & 1
        & 124,389 & 30,821 & 155,210
        & 155,210 & -- \\

        ICU readmission
        & Multiclass & 1
        & 49,982 & 12,546 & 62,528
        & 62,528 & -- \\

        Disease phenotyping
        & Multilabel & 42
        & 329,350 & 82,290 & 411,640
        & 17,288,880 & 1,508,337 \\

        Procedure prediction
        & Multilabel & 3
        & 15,521 & 3,852 & 19,373
        & 51,833 & 3,080 \\

        Medication prediction
        & Multilabel & 86
        & 64,658 & 15,957 & 80,615
        & 6,918,034 & 404,024 \\
        \bottomrule
    \end{tabular}%
    }

    \vspace{2mm}
    \begin{minipage}{\textwidth}
        \footnotesize
        Each multiclass outcome counts as one task.
        Each disease phenotype, procedure type and medication
        class counts as a separate binary task.
        Label counts combine the training and test sets and
        exclude missing labels. Dashes indicate that positive
        label counts are not applicable to multiclass tasks.
    \end{minipage}
\end{table}

\begin{table}[htbp]
    \centering
    \caption{Eligible ICU stays by database and clinical task setting.}
    \label{tab:task_database_coverage}
    \small
    \setlength{\tabcolsep}{5pt}
    \renewcommand{\arraystretch}{1.15}

    \resizebox{\textwidth}{!}{%
    \begin{tabular}{@{}lrrrrrr@{}}
        \toprule
        Database
        & \shortstack{In-hospital\\mortality}
        & \shortstack{Remaining\\ICU LOS}
        & \shortstack{ICU\\readmission}
        & \shortstack{Disease\\phenotyping}
        & \shortstack{Procedure\\prediction}
        & \shortstack{Medication\\prediction} \\
        \midrule
        MIMIC-III
        & 27,211 & 24,666 & 13,715
        & 50,122 & 4,018 & -- \\

        MIMIC-IV
        & 46,140 & 41,917 & 29,077
        & 94,434 & 13,087 & 31,070 \\

        eICU
        & 76,879 & 72,536 & 8,437
        & 195,547 & -- & 41,136 \\

        HiRID
        & 8,989 & -- & --
        & -- & -- & -- \\

        SICdb
        & 9,520 & -- & 5,291
        & 27,084 & -- & -- \\

        EHRSHOT
        & 781 & 842 & 797
        & 1,870 & -- & -- \\

        INSPIRE
        & 3,948 & 3,745 & 83
        & 14,179 & -- & -- \\

        NWICU
        & 12,902 & 11,504 & 5,128
        & 28,404 & 2,268 & 8,409 \\
        \midrule
        \textbf{HarmoICU}
        & \textbf{186,370}
        & \textbf{155,210}
        & \textbf{62,528}
        & \textbf{411,640}
        & \textbf{19,373}
        & \textbf{80,615} \\
        \bottomrule
    \end{tabular}%
    }

    \vspace{2mm}
    \begin{minipage}{\textwidth}
        \footnotesize
        Counts include eligible ICU stays in the training
        and test sets combined. Dashes indicate that no ICU
        stays were eligible for the corresponding task setting.
    \end{minipage}
\end{table}